\documentclass{article}

 \usepackage[preprint]{neurips_2026}

\usepackage[utf8]{inputenc} 
\usepackage[T1]{fontenc}    
\usepackage{hyperref}       
\usepackage{url}            
\usepackage{booktabs}       
\usepackage{amsfonts}       
\usepackage{nicefrac}       
\usepackage{microtype}      
\usepackage{xcolor}         
\usepackage{amsmath}
\usepackage{graphicx}       
\usepackage{makecell}
\usepackage{multirow}
\usepackage{tcolorbox}

\newtcolorbox{appendixbox}[1][]{
    colback=gray!10,
    colframe=gray!50!black,
    fonttitle=\bfseries,
    title={附录},
    #1
}
\title{Artificial Intelligence for Predicting Patient Reported Outcome Measures (PROMs) Scores from Free Text: A Proof-of-Concept Study with the EuroQol-5D-3L and Transformer Models}

\author{%
Arivazhagan Karunakaran$^{1}$,
Mehul Motani$^{2}$,
Evangelos Kontopantelis$^{1}$,
Jose M. Valderas$^{1,*}$ \\[4pt]
$^{1}$Centre for Research in Health Systems Performance and Department of Medicine,\\
Yong Loo Lin School of Medicine, National University of Singapore, Singapore \\[2pt]
$^{2}$Department of Electrical and Computer Engineering,\\
College of Design and Engineering, National University of Singapore, Singapore \\[4pt]
$^{*}$Corresponding author: \texttt{jmvalderas@nus.edu.sg}
}

\begin{document}

\maketitle

\begin{abstract}
\textbf{Background}
Patient-reported outcomes measures (PROMs) have become an important tool in measuring a patient’s health status from their own perspective; however, they are typically measured using standardized questionnaires which do not account for each patient's unique experience of health. Recent improvements in Natural Language Processing (NLP) provide new possibilities to extract PROM scores from unstructured or free-text patient narratives; however, the feasibility and minimal data requirements needed to accomplish this task remain uncertain. 

\textbf{Objective}
To assess the practicality of transformer-based models for predicting EuroQol EQ-5D-3L scores from patient narratives and to evaluate minimum data requirements, narrative length and data augmentation effects.

\textbf{Methods}
This proof-of-concept study used synthetically generated patient narratives to evaluate methodological feasibility. Three transformer models (BERT, BioBERT, DistilBERT) were fine-tuned for regression from patient narratives representing all 243 EQ-5D-3L health states. The performance of the models in various scenarios including a range of sample sizes (n=100–850), narrative length (100–1000 words), and data augmentation conditions were compared. The performance of the models was assessed through fivefold cross-validation and additional validation on datasets created by ChatGPT and DeepSeek. 

\textbf{Results}
Each model was able to predict EQ-5D-3L scores using each of the different configurations of data (n=100-850 patients; 100-1000-word narratives). However, optimal results were obtained when training the models with 100-word narratives derived from the largest number of people (n=850), where mean squared error=0.03 (95\% CI: 0.02-0.04), mean absolute error=0.13 (95\% CI: 0.13-0.15), explained variance=0.77 (95\% CI: 0.64-0.77), and intraclass correlation coefficient=0.85 (95\% CI: 0.81-0.87). Furthermore, it was found that the shorter narratives (100 words) performed better than longer narratives (100-1000 words). Additionally, the use of data augmentation improved the predictive performance.

\textbf{Conclusions}
Transformer models show promise in predicting EQ-5D-3L PROM scores from synthetic patient generated narratives, with a minimum of 250 patients providing around 100-word narratives required for reliable performance. The work provides both a methodological basis and empirical standards for AI-based PROM systems. However, clinical implementation will require validation using real patient-authored narratives prior to adoption. If validated, the use of this approach could provide evidence to support the inclusion of a patient's experience as a narrative into standardized outcome measures and support patient-centred healthcare evaluations.

\textbf{keywords}:artificial intelligence; natural language processing; patient reported outcome measures; free text; ChatGPT; DeepSeek
\end{abstract}

\section{Introduction}
\subsection{Background}
The use of Patient Reported Outcome Measures (PROMs), which captures patients view of their own health status, is increasing in clinical practice, health services research and health policy~\citep{valderas2008patient,black2016patient}. PROMs offer a formal and standard means to quantify elements of quality of life, symptom burden and functional health based on direct patient reporting. PROM data are being collected in diverse health care environments and used to assist with the care of individual patients as well as for service evaluation and improvement at the health system level~\citep{black2016patient,valderas2019quality}.

PROM data are typically collected using fixed-response questionnaires, including adaptive methods such as computerized adaptive testing (CAT). Although fixed-response questionnaires can provide efficient and consistent measurement, they may not capture the subtleties of individual experiences of living with illness, particularly when patients want to describe the context, priorities, and changes that occur over time ~\citep{greenhalgh2018proms}. Individuals with similar PROM scores may report different aspects of their health experiences, this highlights additional aspects of the experiences that cannot be captured by 1the standard questions used in the questionnaires ~\citep{greenhalgh2018proms}.

Unstructured patient narratives such as open-text survey responses, free-text comments or digital health diaries can complement PROM data by providing richer contextual information about patient experiences ~\citep{greenhalgh2018proms}. These narratives can offer deeper insight into patient’s subjective experiences, but analysing free-text data systematically is challenging. Natural Language Processing (NLP) provides a means to address this challenge and allows text data to be interpreted computationally on a large scale. Although application of NLP techniques to healthcare data has increased significantly over the past decade, most tools have been developed to analyse clinician-authored notes or structured electronic health records, as opposed to patient-authored narratives ~\citep{seinen2022unstructured}. Deep learning models trained on EHR data can predict multiple outcomes with varying levels of performance across tasks for example, AUROC of about 0.75-0.76 for 30-day readmission and approximately 0.93-0.94 for in-hospital mortality in large scale studies ~\citep{rajkomar2018scalable}. However,these are predominantly centred on structured or clinician authored data and may fail to capture the patients own appraisals of the phenomena of interest.

Recent breakthroughs in transformer-based language models have greatly enhanced the ability of NLP systems to make sense of unstructured text~\citep{huang2019clinicalbert}. These architectures, such as the Bidirectional Encoder Representations from Transformers (BERT), allow for contextual understanding of language~\citep{devlin2018bert}. Transformer models have been applied to clinical prediction tasks, including hospital readmission and other outcomes, using clinical text data~\citep{huang2019clinicalbert,patel2024traditional}. For example, ClinicalBERT has adapted transformer representations to clinical notes and has shown better readmission predictions compared with several baseline text representations~\citep{huang2019clinicalbert}. Domain specific models such as BioBERT have achieved higher accuracy in biomedical and clinical natural language processing tasks using clinical notes, compared with general-domain language models~\citep{lee2020biobert}. While these research findings support that similar approaches could be applied to patient narratives to extract and predict quantitative health indicators, the feasibility of such an approach remains to be established.

To our knowledge this study is among the first to examine whether transformer models can estimate numeric scores from patient-authored free text that approximate patient-reported outcome measures. While transformer models have been used in general health risk stratification, they remain an emerging area of research when it comes to generating patient centred numeric risk scores from narrative text. This pilot study demonstrates the potential to introduce information from patient narratives directly into traditional assessments of health outcomes. We also evaluated key parameters such as the quantity and quality of training data, length of narratives impact model performance. These results provide an empirical basis for leveraging natural language processing (NLP) to enhance patient centred health outcome assessment.

\section{Methods}

\subsection{Study design}
This proof-of-concept investigation employed a comprehensive evaluation framework to assess the feasibility of predicting scores for patient reported outcome measure from unstructured patient narratives using transformer-based natural language processing. 
The study incorporated synthetic narrative generation (see Appendix Figure 1), systematic application of multiple pre-trained transformer models and comparative performance analysis across varying data configurations.

\subsection{The EQ-5D-3L}
The European Quality of Life-5 Dimensions-3 Levels (EQ-5D-3L) was the target outcome measure. 
EQ-5D-3L comprises the following dimensions of HrQoL: mobility, self-care, usual activities, pain/discomfort and anxiety/depression, each with three severity levels (no problems, some problems, and extreme problems), yielding $3^5=243$ possible health states encoded as a 5-digit 
profile (e.g., 11223)~\citep{euroqol1990new}. 
Utility scores were estimated based on the Singapore-specific EQ-5D-3L value set, resulting in a continuous scale from $-0.769$ to $1.0$ ~\citep{luo2014valuation}. 
The supervised models were trained with the EQ-5D-3L utility index as the dependent variable (ground truth), computed from each respondent's 5-digit profile using the Singapore EQ-5D-3L value set. 
In this value set, utilities are anchored at 1 for full health (11111), 0 at dead, and can be negative for states valued worse than death; for Singapore, the observed range is $-0.769$ to $1.0$.

Following the published N3 (no constant) scoring model selected for Singapore, utility scores were obtained with an additive decrement approach relative to full health: for each dimension, level 2 and level 3 indicators contribute decrements and an additional “any level 3” modifier (N3) applies when at least one dimension is at level 3. Formally,
\[
U = 1 - \left(
\sum_{d \in \{\mathrm{MO},\mathrm{SC},\mathrm{UA},\mathrm{PD},\mathrm{AD}\}}
\left[
\beta_{d,2}\mathbf{1}_{[d=2]}
+
\beta_{d,3}\mathbf{1}_{[d=3]}
\right]
+
\gamma_{\mathrm{N3}}\mathbf{1}_{[\text{any level-3}]}
\right)
\]
where $\beta_{d,2}$ and $\beta_{d,3}$ are decrement coefficients, 
$\sum_{d \in \{\mathrm{MO},\mathrm{SC},\mathrm{UA},\mathrm{PD},\mathrm{AD}\}}$
is the sum over the five dimensions, 
$\gamma_{\mathrm{N3}}$ is the coefficient of the N3 modifier, and 
$U$ is the utility score. The coefficient-level scoring equation for 
Singapore (with $M2$, $M3$, $S2$, $S3$, $U2$, $U3$, $P2$, $P3$, $A2$, 
$A3$, and $N3$) is provided in the 
(Appendix Supplementary S1 in Multimedia Appendix 1).

\subsection{Data}
For each of the 243 EQ-5D-3L health states, we generated patient narratives at three lengths (100, 250, and 1,000 words) with diverse sociodemographic characteristics using two large language models. 
ChatGPT-4o-mini was used to generate narratives for model development (seen data), and both ChatGPT and DeepSeek-V3 was used to generate additional narratives for model evaluation (unseen data) ~\citep{openai2024chatgpt,openai2024api,liu2024deepseekv3}. 
Structured prompts elicited realistic health descriptions while explicitly prohibiting direct reference to EQ-5D wording (Appendix Box 1 in Multimedia Appendix 1). 
For every health state we produced five distinct narrative variants, yielding 1,215 unique respondent profiles (243 x 5). 
Each unique profile was subsequently rendered into the three established lengths, resulting in a total of 3,645 synthetic profiles. The predictive labels were applied at the profile level, ensuring consistency across the three length variants. 
The completed corpus comprises approximately 1.6 million words. To make the synthetic data corpus linguistically variable, we created narratives at high temperatures. 
In doing so, we created a higher degree of variability in both lexicon and syntax, as well as a lower amount of deterministic phrasing in the different profiles. 
Although we have an increased level of variability in the LLM-created data compared to that of real patient-authored narratives, LLM-created text is still more structurally coherent than those of patients who author their own narratives. 
Therefore, this research is focused on assessing the feasibility of methodology under controlled conditions as opposed to its clinical utility. 

To normalize the utility PROM score distribution, we applied a reproducible pruning procedure (fixed random seed) that iteratively removed profiles at random while monitoring distributional shape until skewness $< 0.5$ and kurtosis $< 1.0$ were met ~\citep{razali2011power,dagostino1986goodness} in an attempt to limit imbalance as a result of the combinatorial nature of EQ-5D-3L health states generated synthetically; 
however, this process did not intend to meet the assumptions regarding statistical distributions required by transformer regression models, as such models do not assume normality. 
The removal of samples was strictly random and did not target extreme utility values or health states. Therefore, all datasets with a size of at least 243 represented all EQ-5D-3L health states and maintained the entire theoretical range of utility values (-0.769 to 1.0). 
We also understand that real-world Patient Reported Outcome Measure (PROM) utilities can be skewed; the purpose of this method was to provide the best possible distributional stability, to improve cross fold stability and to provide as much comparison as possible across different sample size, rather than to maximize performance. 
Future studies utilizing real patient data will not include any form of distributional correction as it may not be required.

We finally constructed four independent profile-level datasets (N = 850, 400, 250, and 100). 
We started from the full set of 1,215 profiles and ran separate instances of the same pruning procedure to the specified target N ensuring that any dataset with N of 243 or greater contained at least one profile for every possible health state. 
As this was not possible for N = 100 set, we used proportional sampling instead to align the dataset with the overall distribution of EQ-5D dimension marginals and utility quintiles.

As part of our aims to assess the impact of augmentation, a key feature of natural language processing regression tasks, on model performance, we selected four techniques: contextual word replacement, back-translation, synonym replacement and keyboard noise injection~\citep{wei2019eda,feng2021survey,yu2018qanet,miller1995wordnet,sennrich2016improving} to smallest original dataset of N = 100 samples and 100-word narratives. 
Each method generated an additional augmented version of the dataset, resulting in a final combined corpus of 500 samples including original samples. 

[Appendix Figure 1 in Multimedia Appendix 1]

\subsection{Prediction model development}
\subsubsection{Transformers}
\begin{figure}[t]
    \centering
    \includegraphics[width=0.95\linewidth]{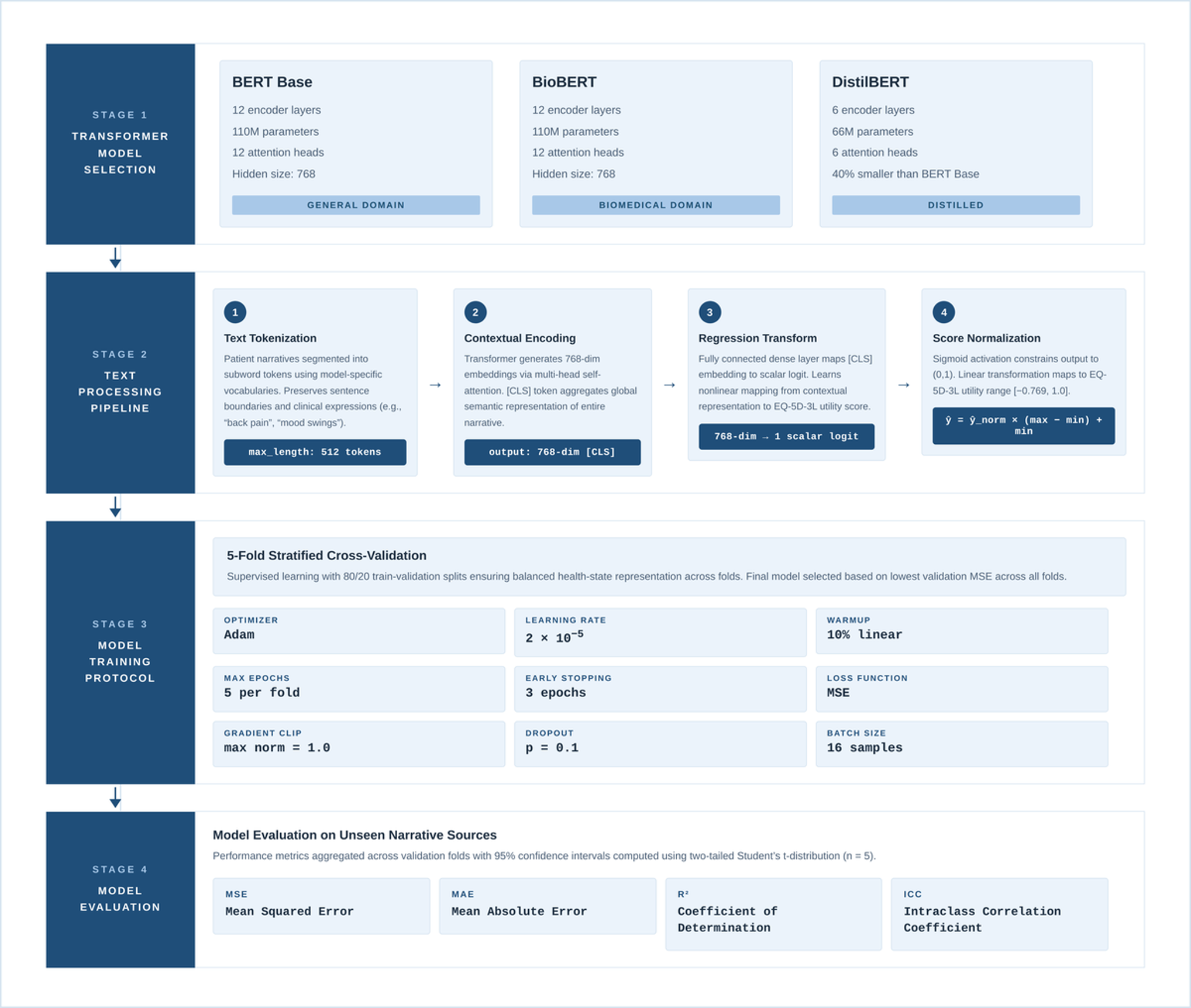}
    \caption{Study design for prediction of PROM scores from Synthetic Patient Narratives. BERT: Bidirectional Encoder Representations from Transformers; BioBERT: Biomedical BERT; DistilBERT: Distilled BERT; CLS: classification token; EQ-5D-3L: EuroQol 5-Dimension 3-Level questionnaire; MSE: mean squared error; MAE: mean absolute error; $R^2$: coefficient of determination; SEM: standard error of the mean; CI: confidence interval; lr: learning rate; Adam: Adaptive Moment Estimation optimizer.}
    \label{fig1}
\end{figure}

Three pre-trained transformer architectures were selected. BERT Base (Bidirectional Encoder Representations from Transformers) consists of a 12-layer architecture with 110 million parameters, trained on large general-domain English text corpora. 
Its bidirectional self-attention mechanism allows contextual interpretation of words, enabling the model to detect semantic cues in patient narratives related to health domains such as pain, anxiety, and mobility limitations~\citep{devlin2018bert}. 
BioBERT shares the same architecture as BERT Base but includes additional pre-training on biomedical corpora-specifically PubMed abstracts and PMC full-text articles totalling approximately 4.5 billion words. 
This domain adaptation enhances the model’s understanding of clinical terminology and health-related language often present in-patient narratives ~\citep{lee2020biobert}. DistilBERT, a compact version created through knowledge distillation, reduces model size while maintaining most of BERT’s representational capacity. 
Its 6-layer configuration, with 66 million parameters (a 40\% reduction), retains about 97\% of BERT’s performance, making it suitable for resource-limited environments where computational efficiency is essential~\citep{sanh2019distilbert}. 
The code and the datasets used for model training and evaluation are attached to (Multimedia Appendix 2). Models were independently developed for each dataset using each of the three architectures (see Figure 1~\ref{fig1}).

\subsubsection{Text tokenization and embedding generation}
Each model implements a standard four-stage prediction pipeline.

\textit{Text preprocessing} involved tokenization using model-specific vocabularies, segmenting narratives into individual tokens while preserving sentence boundaries and punctuation critical for capturing clinical expressions (eg, back pain, mood swings). 
The input sequences were standardized to a fixed length of 512 tokens ensuring consistent transformer input dimensions across samples. 
Inputs shorter than 512 tokens were padded using dynamic padding and sequences exceeding this limit were truncated from the end. 

\textit{Contextual encoding} was performed using the default transformer architecture of the pretrained BERT model, which generates 768-dimensional contextualized embeddings for each token through multi-head self-attention mechanisms. 
Rather than treating each token embedding as an independent predictor, the BERT framework aggregates token-level contextual information through a special [CLS] (classification) token. 
The final hidden state corresponding to the [CLS] token is conventionally interpreted as a semantic representation of the entire input sequence. 
In this study, the [CLS] embedding served as a global vector summarizing the narrative’s overall contextual meaning, thereby representing the patient’s comprehensive health-related information across all five EQ-5D-3L dimensions.

\textit{Regression transformation} to map this high-dimensional [CLS] representation to a scalar outcome, a fully connected dense linear layer was applied to the 768-dimensional [CLS] embedding, producing a single scalar logit for each narrative. 
This step constitutes the regression transformation, where the model learns a nonlinear mapping from the aggregated contextual embedding to the target EQ-5D-3L utility score.

\textit{Score normalization} Finally, a sigmoid activation function was applied to the logit output to constrain predictions within the (0, 1) interval. 
These normalized values were then linearly transformed to the empirical EQ-5D-3L utility range using the equation:
\[
\hat{y} = y_{\mathrm{norm}} \times (\mathrm{max}_{\mathrm{score}} - \mathrm{min}_{\mathrm{score}})
+ \mathrm{min}_{\mathrm{score}}
\]
where $\mathrm{max}_{\mathrm{score}} = 1.0$ and 
$\mathrm{min}_{\mathrm{score}} = -0.769$, consistent with the theoretical range of EQ-5D-3L scores. This transformation ensured that the model's predictions were interpretable within the standardized utility scale.

\subsubsection{Model training}
The model was fine-tuned using 5-fold stratified cross-validation, ensuring balanced health-state representation across folds. 
Each fold utilized an 80/20 train-validation split to generate stable, out-of-sample performance estimates and minimize overfitting. For the optimizer, Adam was used with an initial learning rate of rate $2\times10^{-5}$, featuring a 10\% linear warmup to minimize Mean Squared Error (MSE)~\citep{das2004mse,kingma2014adam}. 
Gradient clipping (max norm = 1.0) and dropout (p = 0.1) were applied to prevent gradient explosion and enhance generalization, respectively~\citep{pascanu2013difficulty,srivastava2014dropout}. Training was limited to five epochs per fold, with early stopping triggered after three epochs of stagnant validation MSE. Final models were selected based on the lowest validation MSE. 
Aggregate performance was reported as the mean across all folds, with 95\% confidence intervals calculated using the standard error of the mean (SEM) with a two-tailed Student’s t-distribution (n=5) ~\citep{student1908probable}.

\subsubsection{Performance threshold}
We defined minimum performance thresholds to identify models suitable for clinical application, informed by established psychometric conventions and predictive modelling standards. 
For all error-based metrics, lower values indicate better performance~\citep{robeson2023decomposition}. A mean squared error (MSE) $\le 0.05$ was specified to reflect adequately low prediction based on study defined criteria. Mean absolute error (MAE) values were evaluated on a continuous scale, with lower values indicating greater accuracy; MAE values falling within the range commonly reported in EQ-5D mapping studies (approximately 0.12–0.14) were considered clinically acceptable~\citep{peak2018predicting}. 
Models with $R^2 \ge 0.60$ were considered to explain enough variance for clinical application~\citep{chicco2021coefficient}. Reliability was evaluated by the intraclass correlation coefficient (ICC), and ICC values $\ge0.75$ were considered to indicate good reliability based on widely accepted psychometric criteria~\citep{koo2016guideline}. 

\clearpage
\subsection{Prediction model performance metrics}
To evaluate the predictive performance of BERT, DistilBERT and BioBERT, we employed multiple evaluation strategies and metrics to assess both accuracy and reliability. 
Initially, the dataset was partitioned into training (80\%) and validation (20\%) subsets to ensure that the training portion was stratified to maintain representativeness across the full spectrum of health states. 
To enhance robustness, additional unseen test sets were derived with ChatGPT and DeepSeek-generated narratives to examine cross platform generalizability. 

\subsubsection{Performance metrics}
The following indices were employed to evaluate the model performance: 

Mean Squared Error (MSE): average squared difference between predicted and actual EQ-5D-3L utility scores. Models with MSE closer to 0 has better predictive accuracy.
\[
\mathrm{MSE} = \frac{1}{n}\sum_{i=1}^{n}(y_i-\hat{y}_i)^2
\]

Mean Absolute Error (MAE): quantifies the average absolute difference between predicted and actual EQ-5D-3L scores, providing an interpretable measure of prediction accuracy~\citep{robeson2023decomposition}. 
Lower values are better, as they reflect smaller average errors.
\[
\mathrm{MAE} = \frac{1}{n}\sum_{i=1}^{n}|y_i-\hat{y}_i|
\]
 
R-squared ($R^2$): represents the proportion of variance in observed EQ-5D-3L scores that is explained by model predictions. 
A value approaching 1.0 signifies stronger explanatory power~\citep{chicco2021coefficient}.
\[
R^2 = 1-\frac{\sum_{i=1}^{n}(y_i-\hat{y}_i)^2}
{\sum_{i=1}^{n}(y_i-\bar{y})^2}
\]

where $y_i$ = actual values and $y_i$ = predicted values and n = number of observations.

Intraclass Correlation Coefficient (ICC): assesses the degree of concordance between predicted and actual scores, providing a measure of both consistency and absolute agreement. Higher values indicate better agreement, with values closer to 1 ~\citep{koo2016guideline}.

where $MS_B$= mean square between subjects, $MS_W$= mean square within subjects, k = number of ratings per subject.

\section{Results}
\subsection{Data descriptives}
Demographics were similarly distributed across the four datasets (N = 100, 250, 400 and 850) (Appendix Table 1 in Multimedia Appendix 1). 
The age distributions were between 41.4 and 44.0 years, gender ratios were almost equal with 49–53\% of the samples being female, and all populations had similar diversity in terms of ethnicity: Chinese (23–27\%), Malay (23–30\%), Indian (22–25\%), and other ethnicities (23–24\%). 
Average EQ5d-3L utility scores ranged from –0.03 to –0.06 (SD: 0.33–0.35) while the range of scores included the full spectrum of potential utility values (–0.76–1.00) for each dataset.

\subsection{Model performance across architectures}
\begin{figure}[t]
    \centering
    \includegraphics[width=0.95\linewidth]{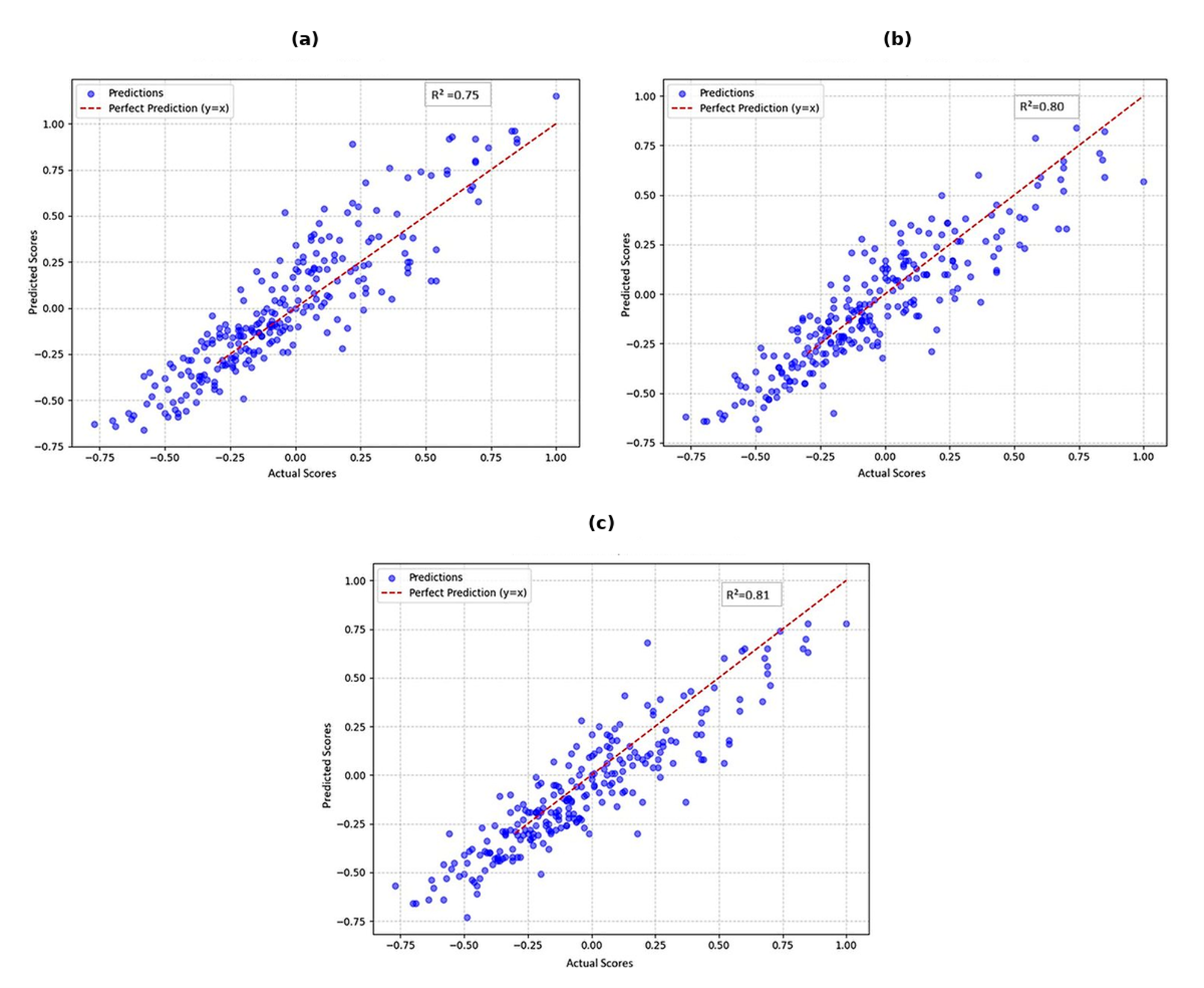}
    \caption{Model performance on the unseen test data: observed vs predicted EQ-5D-3L utility scores (100 words, n= 850). (a) BERT test data predictions, (b) BioBERT test data predictions, (c) DistilBERT test data predictions. $R^2$: coefficient of determination}
    \label{fig2}
\end{figure}

No single BERT architecture consistently outperformed the others across all configurations (Appendix Tables 2 in Multimedia Appendix 1). 
Prediction bias was assessed as the mean observed–predicted difference in EQ-5D-3L utility scores and is reported as mean $\pm$ standard deviation (SD). 
For 100-word narratives, BioBERT showed the smallest bias (0.02 $\pm$ 0.14 utility units), while at 250 words it demonstrated similar accuracy (0.01 $\pm$ 0.19), and DistilBERT showed a tendency toward overestimation (–0.05 $\pm$ 0.19). 
For 1,000-word narratives, DistilBERT was the closest to observed scores (–0.01 $\pm$ 0.24), while BioBERT displayed the most underprediction (0.06 $\pm$ 0.22). DistilBERT had the smallest spread in prediction errors for all narrative lengths, although there were at least some overlaps in the error distributions for all models. 
All models reached the preset performance criteria (MSE, MAE), and reliability was good to excellent (ICC > 0.82). 
Model performance decreased when evaluated on DeepSeek generated narratives with MSE values approximately 15-20\% higher than ChatGPT generated test sets. 
Across unseen test data from (Figure 2: a, b, c\ref{fig2}) all three encoders show strong correlation between actual EQ-5D-3L scores and predictions with points clustering around the identity red line. 
Model fit improves steadily from BERT ($R^2$ = 0.75) to BioBERT ($R^2$ = 0.80), and DistilBERT achieves the best overall performance ($R^2$ = 0.81). 
DistilBERT also shows the tightest spread of errors, particularly in the mid-range of the scale (roughly -0.25 to 0.50), which aligns with its higher explained variance. 
BioBERT performs similarly well in this region, likely benefiting from its exposure to biomedical terminology. BERT base slightly lags the other two models for much of the range but still performs well overall. 

\subsection{Impact of sample size on model performance}
The predictive capability of the model for the unseen test data in DeepSeek also had a positive trend in relation to the number of samples used (see Table 1\ref{tab1}). 
The highest number of samples (N=850) resulted in the best predictions based on the lowest error (MSE=0.03, MAE=0.13), the highest explained variance ($R^2$=0.77) and the highest reliability (ICC=0.85). 
However, there were some trends where the quality of predictive performance declined as sample sizes were reduced. 
With sample size N=400, the MSE=0.05, MAE=0.16, R2=0.56, ICC=0.77; and sample size N=250 produced an MSE=0.06, MAE=0.20, R2=0.61, ICC=0.78. 
However, when sample size was N=100 the MSE=0.24, MAE=0.47, R2=-5.62 and ICC=0.14. These results indicate that the predictive performance of the model is acceptable when using N>250 but unacceptable when using less than N=100.

\begin{table}[t]
\caption{Predictive performance of optimal transformer models across training sample sizes evaluated on unseen 100-word narratives.}
\label{tab1}
\centering
\begin{tabular}{llcccc}
\toprule
Sample size & Best model & MSE & MAE & $R^2$ & ICC \\
& & (95\% CI) & (95\% CI) & (95\% CI) & (95\% CI) \\
\midrule
$N=850$ 
& BERT base 
& \textbf{0.03} & \textbf{0.13} & \textbf{0.77} & \textbf{0.85} \\
& 
& \textbf{(0.02, 0.04)}
& \textbf{(0.13, 0.15)}
& \textbf{(0.64, 0.77)}
& \textbf{(0.81, 0.87)}
\\[2mm]

$N=400$
& DistilBERT
& 0.05
& 0.16
& 0.56
& 0.77\\
&
& (0.03, 0.06)
& (0.13, 0.18)
& (0.40, 0.66)
& (0.68, 0.81)
\\[2mm]

$N=250$
& DistilBERT
& 0.06
& 0.20
& 0.61
& 0.78\\
&
& (0.05, 0.08)
& (0.17, 0.24)
& (0.41, 0.73)
& (0.69, 0.84)
\\[2mm]

$N=100$
& BioBERT
& 0.24
& 0.47
& -5.62
& 0.14\\
&
& (0.18, 0.31)
& (0.40, 0.54)
& (-12.93, -3.03)
& (0.05, 0.24)
\\
\bottomrule
\end{tabular}

\vspace{2mm}

\raggedright
\footnotesize
$^{a}$ MSE: Mean Squared Error.\\
$^{b}$ MAE: Mean Absolute Error.\\
$^{c}$ $R^2$: Coefficient of Determination.\\
$^{d}$ ICC: Intraclass Correlation Coefficient.\\
$^{e}$ Values in bold denote the best performance for each metric.
\end{table}
\subsection{Impact of narrative length size on model performance}
The model performed differently based upon narrative length as seen in Table 2\ref{tab2}. 
The best model performance was found for the 100-word narratives at an N of 850 (MAE=0.13, MSE=0.03, $R^2$=0.77, ICC=0.85). 
When the narrative length was extended to 250 words, the model's prediction errors increased (MSE=0.05), and it had less ability to explain the variance (R²=0.63) while its reliability decreased slightly (ICC=0.79). 
For 1,000-word narratives, there were greater declines in model performance (MSE=0.06, MAE=0.18, $R^2$=0.52, ICC=0.73). 
In general, short narratives were associated with both less prediction error and more explained variance than longer narratives regardless of architecture. 

\begin{table}[t]
\caption{Predictive performance of optimal transformer models across narrative lengths evaluated on unseen data (N=850).}
\label{tab2}
\centering
\begin{tabular}{llcccc}
\toprule
Narrative length & Best model & MSE & MAE & $R^2$ & ICC \\
& & (95\% CI) & (95\% CI) & (95\% CI) & (95\% CI) \\
\midrule

100 words 
& BERT base
& \textbf{0.03}
& \textbf{0.13}
& \textbf{0.77}
& \textbf{0.85}
\\
&
&
\textbf{(0.02--0.04)}
&
\textbf{(0.13--0.15)}
&
\textbf{(0.64--0.77)}
&
\textbf{(0.81--0.87)}
\\[2mm]

250 words
& BERT base
& 0.05
& 0.15
& 0.63
& 0.79
\\
&
&
(0.04--0.06)
&
(0.14--0.17)
&
(0.55--0.70)
&
(0.73--0.83)
\\[2mm]

1000 words
& BERT base
& 0.06
& 0.18
& 0.52
& 0.73
\\
&
&
(0.05--0.07)
&
(0.17--0.20)
&
(0.41--0.60)
&
(0.67--0.77)
\\

\bottomrule
\end{tabular}

\vspace{2mm}

\raggedright
\footnotesize
$^{a}$ MSE: Mean Squared Error.\\
$^{b}$ MAE: Mean Absolute Error.\\
$^{c}$ $R^2$: Coefficient of Determination.\\
$^{d}$ ICC: Intraclass Correlation Coefficient.\\
$^{e}$ Values in bold denote the best performance for each metric.
\end{table}
\subsection{Impact of data augmentation}
Data augmentation appeared to produce the most pronounced improvements on the unseen DeepSeek test datasets, which represent a greater degree of distributional shift relative to the training data. 
Types of methods used to produce data augmentation are briefly described in the (Appendix Supplement 2 in Multimedia Appendix 1). 
Across all architectures, augmentation was associated with reductions in prediction error and improvements in reliability metrics. 
For the smallest dataset (N = 100), augmentation decreased the MSE by around 65–75\% and the MAE by around 50–60\%, respectively, and explained variance values on the negative side (as low as -6.98) shifted to positive and potentially clinically interpretable values. 
From poor agreement (ICC about 0.12-0.14) for the first estimate, the reliability estimates also rose to moderate agreement (ICC up to 0.56). 
These results indicate that augmentation might serve to reduce model instability and enhance generalisability when models are tested on narratives created out of the training distribution. 
Relatedly, the pattern of results is consistent across BERT Base, BioBERT, and DistilBERT, suggesting that the observed effects are more likely due to an increase in linguistic variability and data coverage rather than differences in model architecture. 
Taken together, these findings suggest that data augmentation could be a crucial methodological approach for enabling PROM regression modelling, especially in resource-limited contexts and in utilisation involving heterogeneous or cross-platform patient narratives.

\begin{table}[t]
\caption{Comparative performance of BERT architectures (N = 850; 100-word narratives).}
\label{tab3}
\centering
\begin{tabular}{llcccc}
\toprule
Model & Dataset & MSE & MAE & $R^2$ & ICC \\
& & (95\% CI) & (95\% CI) & (95\% CI) & (95\% CI) \\
\midrule

\multirow{3}{*}{\makecell{BERT\\base}}
& 80/20 5-fold CV
(ChatGPT)
& 0.03
& 0.13
& 0.76
& 0.87
\\
&
& (0.02, 0.03)
& (0.11, 0.15)
& (0.67, 0.84)
& (0.84, 0.91)
\\
\cmidrule{2-6}

&
Unseen Data
(ChatGPT)
& 0.03
& 0.13
& 0.75
& 0.89
\\
&
& (0.02, 0.04)
& (0.12, 0.14)
& (0.66, 0.81)
& (0.85, 0.92)
\\
\cmidrule{2-6}

&
Unseen Data
(DeepSeek)
& \textbf{0.03}
& \textbf{0.13}
& \textbf{0.77}
& \textbf{0.85}
\\
&
& \textbf{(0.02, 0.04)}
& \textbf{(0.13, 0.15)}
& \textbf{(0.64, 0.77)}
& \textbf{(0.81, 0.87)}
\\

\midrule

\multirow{3}{*}{\makecell{Bio\\BERT}}
& 80/20 5-fold CV
(ChatGPT)
& 0.03
& 0.12
& 0.78
& 0.88
\\
&
& (0.02, 0.03)
& (0.11, 0.14)
& (0.73, 0.82)
& (0.86, 0.90)
\\
\cmidrule{2-6}

&
Unseen Data
(ChatGPT)
& 0.02
& 0.12
& 0.80
& 0.90
\\
&
& (0.02, 0.03)
& (0.10, 0.13)
& (0.75, 0.85)
& (0.87, 0.92)
\\
\cmidrule{2-6}

&
Unseen Data
(DeepSeek)
& 0.03
& 0.14
& 0.72
& 0.84
\\
&
& (0.03, 0.04)
& (0.12, 0.15)
& (0.64, 0.77)
& (0.80, 0.88)
\\

\midrule

\multirow{3}{*}{\makecell{Distil\\BERT}}
& 80/20 5-fold CV
(ChatGPT)
& 0.03
& 0.13
& 0.76
& 0.88
\\
&
& (0.02, 0.03)
& (0.12, 0.14)
& (0.74, 0.78)
& (0.86, 0.89)
\\
\cmidrule{2-6}

&
Unseen Data
(ChatGPT)
& 0.02
& 0.12
& 0.81
& 0.90
\\
&
& (0.02, 0.03)
& (0.11, 0.13)
& (0.74, 0.85)
& (0.86, 0.92)
\\
\cmidrule{2-6}

&
Unseen Data
(DeepSeek)
& 0.04
& 0.14
& 0.68
& 0.82
\\
&
& (0.03, 0.05)
& (0.13, 0.16)
& (0.60, 0.75)
& (0.78, 0.86)
\\

\bottomrule
\end{tabular}

\vspace{2mm}

\raggedright
\footnotesize
$^{a}$ MSE: Mean Squared Error.\\
$^{b}$ RMSE: Root Mean Squared Error.\\
$^{c}$ MAE: Mean Absolute Error.\\
$^{d}$ $R^2$: Coefficient of Determination.\\
$^{e}$ ICC: Intraclass Correlation Coefficient.\\
$^{f}$ 95\% CI: Confidence Interval.\\
$^{g}$ CV: Cross-validation.\\
$^{h}$ n: Number of samples.\\
$^{i}$ Values in bold denote the best performing BERT model.
\end{table}
\subsection{Minimum data requirements}
We looked at the volume of data needed for reliable performance. 
It appears one can get decent prediction accuracy and reliability scores with just 250 patients (entire range) and approximately 100-word narrative. 
At that point, the model’s performance reaches or nearly attains our target benchmarks: MSE stays at or below 0.05, MAE lands within clinically acceptable limits, $R^2$ reaches at least 0.60, and ICC comes to 0.75 or higher. 
Once we expanded the sample size, results improved further. With 850 patients, the model didn’t just meet the criteria, it outperformed rest of samples sizes and gave the most reliable predictions across all evaluation datasets (see Table 1-3; Appendix Table 3-19 in Multimedia Appendix 1). 

\section{Discussion}
\subsection{Principal findings}
This proof-of-concept shows that transformer models able to accurately estimate EQ-5D-3L PROM scores from patient narratives with good accuracy. 
Interestingly, the models worked best when the patient stories were around 100 words long. Making the narratives longer didn’t help but it just added noise. 
So, shorter responses aren’t just easier for patients; they make the models more efficient, and it is important to point out that all the narratives in this study were synthetic. 
Before this is implemented in a healthcare facility, the models need to be tested on real patient stories. The study established some data minimums. 
A minimum of 250 patients generating narratives approximately 100 words in length is required to establish the baseline for reliable prediction. 
Expanding the size of the dataset to 850 patients provides even greater stability of predictions and reduces error. These quantities serve as an initial guide for any organization looking to implement AI-based PROM systems.

\subsection{Comparison with existing literature}
Studies that evaluate the predictive capability of health status from textual information (such as clinical notes or structured electronic health records), have demonstrated success in forecasting patient health status~\citep{seinen2022unstructured,rajkomar2018scalable}. 
Consistent with this literature, our findings also support the feasibility of forecasting PROM scores from narrative text and provide additional insight into how performance varies with narrative length and amount of training data used. 
Model performance in this study was comparable to prior EQ-5D mapping and related health outcome prediction work. 
MAE values observed in this study (0.12–0.14) were consistent with those reported in EQ-5D mapping studies and are commonly considered acceptable for clinical interpretation~\citep{peak2018predicting}. 
MSE values observed in this study (0.03–0.05) further indicate low prediction error. 
Explained variance and agreement measures (R² and ICC values >0.80) observed in this study exceeded commonly used benchmarks for regression explanatory power and reliability respectively~\citep{chicco2021coefficient,koo2016guideline}. 
While direct comparisons across studies are limited by differences in study design, modelling techniques and data sources, the performance ranges observed here are broadly consistent with prior healthcare predictive modelling studies ~\citep{seinen2022unstructured,rajkomar2018scalable,peak2018predicting}, supporting the potential utility of the proposed methodology.

\subsection{Interpretation of Key Findings}
\subsubsection{Narrative Length}
Shorter narrative lengths were associated with higher predictive performance across all measures used for evaluation. 
One explanation for this relationship could be that longer synthetic narratives contain extraneous detail. 
Longer synthetic narratives may contain additional information (that does not relate to the PROMs) that dilutes the impact of clinically relevant details contained in the larger context of a narrative. 
The results from this study show that shorter narratives provided better predictions of PROMs than longer narratives; however, part of the observed difference could be due to structural limitations in the models used (eg, BERT, BioBERT, and DistilBERT) since they are limited by a maximum of 512 input tokens, which would truncate longer narratives and limit their ability to capture extended contextual information.

\subsubsection{Model Selection}
The ability to use domain-specific pretraining to improve biomedical text processing is commonly reported; however, the results from this study suggest that in a context where general-domain BERT achieves similar cross-platform predictive performance as domain-specific models, domain adaptation may also decrease the potential for generalisability across different types of narrative ~\citep{huang2019clinicalbert,devlin2018bert,lee2020biobert} (ie, different types of clinical data). 
The ability to achieve similar predictive performance but with less computation required by DistilBERT, indicates that it has the potential to be an advantage for implementing clinical applications on a larger scale~\citep{sanh2019distilbert}.

\subsubsection{Sample Size}
These results showed that, similar to previous studies on predictive modelling in healthcare~\citep{seinen2022unstructured,rajkomar2018scalable,patel2024traditional}, predictive accuracy was greater with an increase in training data. 
The model demonstrated a significant improvement in performance at approximately N=250. Following N=250, the model’s ability to predict consistently across all evaluation metrics improved significantly. 
A critical observation was made when evaluating the use of the larger training sets (N $\ge$ 243) including N=250. Each of the 243 possible EQ-5D-3L health states were included in the training set at least one time, therefore all health states within the utility space had been completely captured. 
In comparison to the larger training sets, smaller training sets (for example N=100) did not provide reliable or consistent predictions due to their inability to represent all health states in the dataset.

\subsubsection{Data Augmentation}
Although data augmentation appears to result in more robust models as evidenced by their performance using datasets created by other language models, the improvement in robustness was most pronounced using the DeepSeek dataset; this is likely due to the larger distributional shift in this dataset compared to the other datasets. 
The data augmentation strategy also appears to promote a better understanding of the relationship between the various components of the narrative content (lexical/syntactical) and the PROM scores. 
As the benefits of data augmentation were identified in all three model architecture types, it is reasonable to conclude that these improvements in model performance are related to improvements in the linguistic coverage of the models rather than differences in model capacity. 
The results of this study are similar to those reported by researchers who have shown that the use of data augmentation improves the robustness and generalizability of natural language processing models, especially in low resource environments~\citep{wei2019eda,feng2021survey,sennrich2016improving}.

\subsubsection{Strengths and Limitations}
The study has several advantages. 
This study used an extensive evaluation framework across multiple model architectures, narrative lengths and dataset sizes. 
The robust cross-validation in addition to use of external unseen test datasets helped assess the ability of models to generalize. 
Practical application thresholds for model usage in clinical environments were established by using explicit performance thresholds.

There are several potential drawbacks to consider. 
The study used artificially generated narratives (synthetic), which may not reflect the language variation and emotional content present in actual patient-generated narratives. 
Therefore, performance metrics reported here represent methodological feasibility rather than clinical validity. 
The study only examined narratives written in the English language and only utilized one PROM instrument. 
While cross-platform validation was used as part of this research, we did not evaluate performance across demographic or disease-specific subgroups. 
In addition, as demonstrated in the smallest dataset configurations, limited representation across health states occurred; therefore, it is critical to use sufficient volume and full range of training data. 
Similar challenges of generalizability and transfer across text sources have been noted in prior work on clinical prediction using unstructured text~\citep{seinen2022unstructured}.

\subsubsection{Future Research Directions}
Future research should validate this approach using real-world patient narratives to determine whether it is clinically viable. 
This includes assessing model performance across different patient demographics, languages, and PROM instruments. 
The integration of multimodal data sources (such as structured clinical data and clinician-authored notes) could further improve predictive performance~\citep{seinen2022unstructured,rajkomar2018scalable}. 
There also needs to be research into the models' interpretability and explainability as well as how they are perceived by clinicians and patients to increase their trust and acceptance for clinical use. 
Future work will investigate how BERT based encoders compare to traditional NLP methods in terms of their ability to predict scores. Lastly, methods that adaptively collect and provide immediate feedback on the quality of the narratives collected from patients can help improve the quality of the narratives provided by patients while still improving patient acceptance and accuracy of predictions.

\subsubsection{Recommendations}
These results indicate the viability of AI-based methods that transforms patients free-text reports of their experiences into a set of scores in alignment with PROMs. 
The performance of our models significantly improved when they were trained on approximately 250 patient's narratives which were roughly 100 words each. 
However, additional validation of these results is necessary to identify the best sample size for the varying settings in which these systems would operate. 
An initial phased implementation of a system to assist healthcare organizations could include pilot studies using smaller sets of data, followed by expansion of the number of participants once system performance is stable. 
In addition to developing structured prompts that encourage patients to report clearly and concisely about their health, it is also important to develop quality assurance processes to ensure clarity and interpretability of responses from patients.

\section{Conclusions}
This study suggests that NLP models based on transformers, trained and tested using patient-generated narratives, could be effective at predicting EQ-5D-3L PROM scores as accurately as previously studied approaches for EQ-5D mapping and health outcomes. 
The model demonstrated its best predictive capabilities when it was trained with an approximate 250-patient dataset, which represented all possible score ranges and narrative length of around 100 words.

The findings of this study demonstrate the feasibility of using unstructured (free-text), patient-generated narratives, as part of a larger framework of standardized patient-reported outcome measures (PROMs). 
While this study presents initial evidence for the use of such methods to measure patient-centred outcomes within healthcare systems and there remains a need for additional validation of such methods using patient-generated data from actual clinical settings before they may be integrated into routine practice.

\section{Acknowledgments}
Artificial intelligence was not used in the writing of this manuscript. ChatGPT was used for synthetic data collection. 
All scientific content and analyses were conducted and verified by the author.

\section{Funding}
This work was funded by National University of Singapore's startup grant awarded to Prof Jose M Valderas (NUHSRO/2022/034/Startup/04)

\section{Data Availability}
The datasets used in this study are available in Multimedia Appendix 2. Additional data may be requested from the corresponding author. 

\section{Authors' Contributions}
AK, EC, MM, EK, and JMV contributed to conceptualization. AK and JMV developed the methodology. 
AK prepared the original draft, conducted coding and visualization, and managed project administration. MM, EK, and JMV reviewed and edited the manuscript, while JMV supervised the project. 
All authors reviewed, approved the final manuscript, and consented to its publication.

\section{Conflicts of Interest}
None declared.

\section{Abbreviations}

AI: artificial intelligence

AUC: area under the curve

BERT: bidirectional encoder representations from transformers

BioBERT: biomedical bidirectional encoder representations from transformers 

CAT: computerized adaptive testing

CI: confidence interval

CLS: classification token 

DeepSeek-V3: deepseek version 3 

DistilBERT: distilled bidirectional encoder representations from transformers

EHRs: electronic health records

EQ-5D: euroqol 5-dimension 

EQ-5D-3L: euroqol 5-dimension 3-level 

HrQoL: health-related quality of life

ICC: intraclass correlation coefficient

LLM: large language model

MAE: mean absolute error

MSE: mean squared error

NLP: natural language processing

PROMs: patient-reported outcome measures

$R^2$: coefficient of determination

SD: standard deviation

SEM: standard error of the mean

\bibliographystyle{unsrtnat}
\bibliography{refs} 

@article{valderas2008patient,
  title={Patient reported outcome measures: a model-based classification system for research and clinical practice},
  author={Valderas, Jose M and Alonso, Jordi},
  journal={Quality of Life Research},
  volume={17},
  number={9},
  pages={1125--1135},
  year={2008},
  doi={10.1007/s11136-008-9396-4}
}

@article{black2016patient,
  title={Patient-reported outcomes: pathways to better health, better services, and better societies},
  author={Black, Nick and Burke, Laura and Forrest, Christopher B and others},
  journal={Quality of Life Research},
  volume={25},
  number={5},
  pages={1103--1112},
  year={2016},
  doi={10.1007/s11136-015-1168-3}
}

@article{valderas2019quality,
  title={Quality of care assessment for people with multimorbidity},
  author={Valderas, Jose M and Gangannagaripalli, Jyothi and Nolte, Ellen and others},
  journal={Journal of Internal Medicine},
  volume={285},
  number={3},
  pages={289--300},
  year={2019},
  doi={10.1111/joim.12881}
}

@article{greenhalgh2018proms,
  title={How do patient reported outcome measures (PROMs) support clinician-patient communication and patient care? A realist synthesis},
  author={Greenhalgh, Joanne and Gooding, Kath and Gibbons, Elizabeth and others},
  journal={Journal of Patient-Reported Outcomes},
  volume={2},
  pages={42},
  year={2018},
  doi={10.1186/s41687-018-0061-6}
}

@article{seinen2022unstructured,
  title={Use of unstructured text in prognostic clinical prediction models: a systematic review},
  author={Seinen, Tessa M and Fridgeirsson, Einar A and Ioannou, Sophia and others},
  journal={Journal of the American Medical Informatics Association},
  volume={29},
  number={7},
  pages={1292--1302},
  year={2022},
  doi={10.1093/jamia/ocac058}
}

@article{rajkomar2018scalable,
  title={Scalable and accurate deep learning with electronic health records},
  author={Rajkomar, Alvin and Oren, Eyal and Chen, Kai and others},
  journal={NPJ Digital Medicine},
  volume={1},
  pages={18},
  year={2018},
  doi={10.1038/s41746-018-0029-1}
}

@misc{huang2019clinicalbert,
  title={ClinicalBERT: Modeling clinical notes and predicting hospital readmission},
  author={Huang, Kexin and Altosaar, Jaan and Ranganath, Rajesh},
  year={2019},
  archivePrefix={arXiv},
  eprint={1904.05342},
  url={https://arxiv.org/abs/1904.05342}
}

@misc{devlin2018bert,
  title={BERT: Pre-training of Deep Bidirectional Transformers for Language Understanding},
  author={Devlin, Jacob and Chang, Ming-Wei and Lee, Kenton and others},
  year={2018},
  archivePrefix={arXiv},
  eprint={1810.04805},
  url={https://arxiv.org/abs/1810.04805}
}

@article{patel2024traditional,
  title={Traditional Machine Learning, Deep Learning, and BERT (Large Language Model) Approaches for Predicting Hospitalizations From Nurse Triage Notes: Comparative Evaluation of Resource Management},
  author={Patel, D and Timsina, P and Gorenstein, L and others},
  journal={JMIR AI},
  volume={3},
  pages={e52190},
  year={2024},
  doi={10.2196/52190}
}

@article{lee2020biobert,
  title={BioBERT: a pre-trained biomedical language representation model for biomedical text mining},
  author={Lee, Jinhyuk and Yoon, Wonjin and Kim, Sungdong and others},
  journal={Bioinformatics},
  volume={36},
  number={4},
  pages={1234--1240},
  year={2020},
  doi={10.1093/bioinformatics/btz682}
}

@article{euroqol1990new,
  title={EuroQol--a new facility for the measurement of health-related quality of life},
  author={{EuroQol Group}},
  journal={Health Policy},
  volume={16},
  number={3},
  pages={199--208},
  year={1990},
  doi={10.1016/0168-8510(90)90421-9}
}

@article{luo2014valuation,
  title={Valuation of EQ-5D-3L health states in Singapore: modeling of time trade-off values for 80 empirically observed health states},
  author={Luo, Nan and Wang, Pei and Thumboo, Julian and Lim, Yee-Wei and Vrijhoef, Hubertus J M},
  journal={PharmacoEconomics},
  volume={32},
  number={5},
  pages={495--507},
  year={2014},
  doi={10.1007/s40273-014-0142-1}
}

@misc{openai2024chatgpt,
  author={OpenAI},
  title={ChatGPT},
  year={2024},
  howpublished={Software},
  note={Version 4o mini},
  url={https://chat.openai.com}
}

@misc{openai2024api,
  author={OpenAI},
  title={OpenAI API documentation},
  year={2024},
  url={https://platform.openai.com/docs}
}

@misc{liu2024deepseekv3,
  title={DeepSeek-V3 Technical Report},
  author={Liu, Aixin and Feng, Benyou and Xue, Bing and others},
  year={2024},
  eprint={2412.19437},
  archivePrefix={arXiv},
  url={https://arxiv.org/abs/2412.19437}
}

@article{razali2011power,
  title={Power comparisons of Shapiro-Wilk, Kolmogorov-Smirnov, Lilliefors and Anderson-Darling tests},
  author={Razali, Nornadiah Mohd and Wah, Yap Bee},
  journal={Journal of Statistical Modeling and Analytics},
  volume={2},
  number={1},
  pages={21--33},
  year={2011}
}

@book{dagostino1986goodness,
  title={Goodness-of-Fit Techniques},
  author={D'Agostino, Ralph B. and Stephens, Michael A.},
  publisher={Marcel Dekker},
  address={New York},
  year={1986}
}

@inproceedings{wei2019eda,
  title={EDA: Easy Data Augmentation Techniques for Boosting Performance on Text Classification Tasks},
  author={Wei, Jason and Zou, Kai},
  booktitle={Proceedings of the 2019 Conference on Empirical Methods in Natural Language Processing},
  year={2019},
  eprint={1901.11196},
  archivePrefix={arXiv},
  url={https://arxiv.org/abs/1901.11196}
}

@inproceedings{feng2021survey,
  title={A Survey of Data Augmentation Approaches for NLP},
  author={Feng, Steven and Gangal, Varun and Wei, Jason and others},
  booktitle={Findings of the Association for Computational Linguistics: EMNLP 2021},
  pages={968--988},
  year={2021},
  doi={10.18653/v1/2021.findings-emnlp.84}
}

@inproceedings{yu2018qanet,
  title={QANet: Combining Local Convolution with Global Self-Attention for Reading Comprehension},
  author={Yu, Adams Wei-Chung and Dohan, David and Luong, Minh-Thang and others},
  booktitle={International Conference on Learning Representations},
  year={2018},
  url={https://openreview.net/forum?id=B14NoYtCW}
}

@article{miller1995wordnet,
  title={WordNet: A Lexical Database for English},
  author={Miller, George A.},
  journal={Communications of the ACM},
  volume={38},
  number={11},
  pages={39--41},
  year={1995},
  doi={10.1145/219717.219748}
}

@inproceedings{sennrich2016improving,
  title={Improving Neural Machine Translation Models with Monolingual Data},
  author={Sennrich, Rico and Haddow, Barry and Birch, Alexandra},
  booktitle={Proceedings of the 54th Annual Meeting of the Association for Computational Linguistics},
  pages={86--96},
  year={2016},
  doi={10.18653/v1/P16-1009}
}

@misc{sanh2019distilbert,
  title={DistilBERT, a distilled version of BERT: smaller, faster, cheaper and lighter},
  author={Sanh, Victor and Debut, Lysandre and Chaumond, Julien and others},
  year={2019},
  eprint={1910.01108},
  archivePrefix={arXiv},
  url={https://arxiv.org/abs/1910.01108}
}

@article{das2004mse,
  title={Mean squared error of empirical predictor},
  author={Das, K. and Jiang, Jing and Rao, J. N. K.},
  journal={The Annals of Statistics},
  volume={32},
  number={2},
  pages={818--840},
  year={2004},
  doi={10.1214/009053604000000201}
}

@misc{kingma2014adam,
  title={Adam: A Method for Stochastic Optimization},
  author={Kingma, Diederik P. and Ba, Jimmy},
  year={2014},
  eprint={1412.6980},
  archivePrefix={arXiv},
  url={https://arxiv.org/abs/1412.6980}
}

@inproceedings{pascanu2013difficulty,
  title={On the Difficulty of Training Recurrent Neural Networks},
  author={Pascanu, Razvan and Mikolov, Tomas and Bengio, Yoshua},
  booktitle={Proceedings of the 30th International Conference on Machine Learning},
  pages={1310--1318},
  year={2013}
}

@article{srivastava2014dropout,
  title={Dropout: A Simple Way to Prevent Neural Networks from Overfitting},
  author={Srivastava, Nitish and Hinton, Geoffrey and Krizhevsky, Alex and Sutskever, Ilya and Salakhutdinov, Ruslan},
  journal={Journal of Machine Learning Research},
  volume={15},
  number={1},
  pages={1929--1958},
  year={2014}
}

@article{student1908probable,
  title={The Probable Error of a Mean},
  author={Student},
  journal={Biometrika},
  volume={6},
  number={1},
  pages={1--25},
  year={1908},
  doi={10.2307/2331554}
}

@article{robeson2023decomposition,
  title={Decomposition of the mean absolute error (MAE) into systematic and unsystematic components},
  author={Robeson, Scott M. and Willmott, Cort J.},
  journal={PLoS ONE},
  volume={18},
  number={2},
  pages={e0279774},
  year={2023},
  doi={10.1371/journal.pone.0279774}
}

@article{peak2018predicting,
  title={Predicting health-related quality of life (EQ-5D-5L) and capability wellbeing (ICECAP-A) in the context of opiate dependence using routine clinical outcome measures: CORE-OM, LDQ and TOP},
  author={Peak, Jonathan and Goranitis, Ilias and Day, Ed and others},
  journal={Health and Quality of Life Outcomes},
  volume={16},
  number={1},
  pages={106},
  year={2018},
  doi={10.1186/s12955-018-0926-7}
}

@article{chicco2021coefficient,
  title={The coefficient of determination R-squared is more informative than SMAPE, MAE, MAPE, MSE and RMSE in regression analysis evaluation},
  author={Chicco, Davide and Warrens, Matthijs J. and Jurman, Giuseppe},
  journal={PeerJ Computer Science},
  volume={7},
  pages={e623},
  year={2021},
  doi={10.7717/peerj-cs.623}
}

@article{koo2016guideline,
  title={A guideline of selecting and reporting intraclass correlation coefficients for reliability research},
  author={Koo, Terry K. and Li, Mae Y.},
  journal={Journal of Chiropractic Medicine},
  volume={15},
  number={2},
  pages={155--163},
  year={2016},
  doi={10.1016/j.jcm.2016.02.012}
}

\newpage
\appendix
\section{Appendix}

\begin{table}[htbp]
\caption{Demographic characteristics of the synthetic datasets}
\label{app_tab1}
\centering
\begin{tabular}{lcccc}
\toprule
\textbf{Characteristics} & 
\multicolumn{4}{c}{\textbf{Values, n (\%)}} \\
\cmidrule(lr){2-5}
& $N=850$ & $N=400$ & $N=250$ & $N=100$ \\
\midrule

Age, mean (SD)
& 44.0 (15.3)
& 43.8 (14.9)
& 43.3 (15.0)
& 41.4 (14.0)
\\
Median
& 44.0
& 43.8
& 43.3
& 42.0
\\
Range (Min--Max)
& 18--70
& 18--70
& 18--70
& 18--70
\\

\midrule

EQ-5D-3L Score
&
&
&
&
\\
Mean (SD)
& -0.05 (0.33)
& -0.05 (0.34)
& -0.06 (0.35)
& -0.06 (0.34)
\\
Median
& -0.07
& -0.09
& -0.10
& -0.08
\\
Range (Min--Max)
& -0.76--1.0
& -0.76--1.0
& -0.76--1.0
& -0.76--1.0
\\

\midrule

Gender, n (\%)
&
&
&
&
\\
Female
& 413 (49)
& 202 (50)
& 124 (50)
& 50 (53)
\\
Male
& 437 (51)
& 198 (50)
& 126 (50)
& 45 (47)
\\

\midrule

Race, n (\%)
&
&
&
&
\\
Chinese
& 210 (25)
& 91 (23)
& 57 (23)
& 26 (27)
\\
Malay
& 212 (25)
& 118 (30)
& 73 (29)
& 26 (27)
\\
Indian
& 212 (25)
& 99 (25)
& 61 (24)
& 21 (22)
\\
Others
& 216 (25)
& 92 (23)
& 59 (24)
& 22 (23)
\\

\midrule

Income Level, n (\%)
&
&
&
&
\\
High
& 152 (18)
& 83 (21)
& 55 (22)
& 14 (15)
\\
Low
& 175 (21)
& 93 (23)
& 53 (21)
& 19 (20)
\\
Lower-Middle
& 174 (20)
& 79 (20)
& 42 (17)
& 18 (19)
\\
Middle
& 188 (22)
& 71 (18)
& 49 (20)
& 21 (22)
\\
Upper-Middle
& 161 (19)
& 74 (18)
& 51 (20)
& 23 (24)
\\

\bottomrule
\end{tabular}

\vspace{2mm}

\raggedright
\footnotesize
$^{a}$ SD: Standard deviation.\\
$^{b}$ N: Number of patients/samples.\\
$^{c}$ n: Count (percentage).
\end{table}
\begin{table}[t]
\caption{Distribution of observed and predicted EQ5D scores (N = 850).}
\label{app_tab2}
\centering
\begin{tabular}{ccccc}
\toprule
\makecell{\textit{Narrative}\\\textit{Length}}
&
\textit{Model}
&
\makecell{\textit{Mean (SD)}\\\textit{Observed}}
&
\makecell{\textit{Mean (SD)}\\\textit{Predicted}}
&
\makecell{\textit{Mean (SD)}\\\textit{Observed - Predicted}}
\\
\midrule

\multirow{3}{*}{\textit{100 words}}
&
Bert base
&
&
0.05 (0.37)
&
-0.04 (0.16)
\\
&
BioBert
&
-0.03 (0.33)
&
-0.05 (0.32)
&
0.02 (0.14)
\\
&
DistilBert
&
&
-0.08 (0.31)
&
0.04 (0.14)
\\

\midrule

\multirow{3}{*}{\textit{250 words}}
&
Bert base
&
&
-0.17 (0.26)
&
0.09 (0.18)
\\
&
BioBert
&
-0.07 (0.32)
&
-0.09 (0.26)
&
0.01 (0.19)
\\
&
DistilBert
&
&
-0.01 (0.24)
&
-0.05 (0.19)
\\

\midrule

\multirow{3}{*}{\textit{1000 words}}
&
Bert base
&
&
-0.02 (0.20)
&
-0.02 (0.23)
\\
&
BioBert
&
-0.04 (0.32)
&
-0.11 (0.21)
&
0.06 (0.22)
\\
&
DistilBert
&
&
-0.03 (0.20)
&
-0.01 (0.24)
\\

\bottomrule
\end{tabular}

\vspace{2mm}

\raggedright
\footnotesize
$^{a}$ N: Number of samples.\\
$^{b}$ SD: Standard deviation.
\end{table}
\begin{table}[t]
\caption{Performance of all models (1000-word narratives, n = 850).}
\label{app_tab3}
\centering
\begin{tabular}{llcccc}
\toprule
Model & Dataset & MSE & MAE & $R^2$ & ICC \\
& & (95\% CI) & (95\% CI) & (95\% CI) & (95\% CI) \\
\midrule

\multirow{6}{*}{\makecell{BERT\\base}}
&
\makecell{80/20 5-fold CV\\(ChatGPT)}
&
0.04
(0.03, 0.05)
&
0.14
(0.12, 0.16)
&
0.65
(0.55, 0.74)
&
0.82
(0.79, 0.85)
\\
&
\makecell{Unseen Data\\(ChatGPT)}
&
0.04
(0.03, 0.05)
&
0.16
(0.14, 0.17)
&
0.65
(0.55, 0.72)
&
0.82
(0.78, 0.85)
\\
&
\makecell{Unseen Data\\(DeepSeek V3)}
&
\textbf{0.06}
\textbf{(0.05, 0.07)}
&
\textbf{0.18}
\textbf{(0.17, 0.20)}
&
\textbf{0.52}
\textbf{(0.41, 0.60)}
&
\textbf{0.73}
\textbf{(0.67, 0.77)}
\\

\midrule

\multirow{6}{*}{\makecell{Bio\\BERT}}
&
\makecell{80/20 5-fold CV\\(ChatGPT)}
&
0.05
(0.03, 0.05)
&
0.15
(0.12, 0.16)
&
0.62
(0.55, 0.72)
&
0.81
(0.79, 0.84)
\\
&
\makecell{Unseen Data\\(ChatGPT)}
&
0.07
(0.06, 0.08)
&
0.23
(0.21, 0.24)
&
0.37
(0.20, 0.49)
&
0.69
(0.63, 0.73)
\\
&
\makecell{Unseen Data\\(DeepSeek V3)}
&
0.07
(0.06, 0.08)
&
0.23
(0.21, 0.25)
&
0.36
(0.20, 0.48)
&
0.64
(0.58, 0.70)
\\

\midrule

\multirow{6}{*}{\makecell{Distil\\BERT}}
&
\makecell{80/20 5-fold CV\\(ChatGPT)}
&
0.04
(0.03, 0.05)
&
0.14
(0.11, 0.17)
&
0.60
(0.57, 0.71)
&
0.80
(0.77, 0.86)
\\
&
\makecell{Unseen Data\\(ChatGPT)}
&
0.05
(0.05, 0.06)
&
0.19
(0.18, 0.21)
&
0.52
(0.39, 0.61)
&
0.78
(0.73, 0.82)
\\
&
\makecell{Unseen Data\\(DeepSeek V3)}
&
0.06
(0.05, 0.08)
&
0.20
(0.18, 0.22)
&
0.44
(0.32, 0.54)
&
0.72
(0.67, 0.76)
\\

\bottomrule
\end{tabular}

\vspace{2mm}

\raggedright
\footnotesize
$^{a}$ MSE: Mean Squared Error.\\
$^{b}$ RMSE: Root Mean Squared Error.\\
$^{c}$ MAE: Mean Absolute Error.\\
$^{d}$ $R^2$: Coefficient of Determination.\\
$^{e}$ ICC: Intraclass Correlation Coefficient.\\
$^{f}$ 95\% CI: Confidence Interval.\\
$^{g}$ CV: Cross-validation.\\
$^{h}$ n: Number of samples.\\
$^{i}$ Values in bold denote the best performing BERT model.
\end{table}
\begin{table*}[t]
\caption{Performance of all models (1000-word narratives, n = 400).}
\label{app_tab4}
\centering
\begin{tabular}{llcccc}
\toprule
Model & Dataset & MSE & MAE & $R^2$ & ICC \\
& & (95\% CI) & (95\% CI) & (95\% CI) & (95\% CI) \\
\midrule

\multirow{6}{*}{\makecell{BERT\\base}}
&
\makecell{80/20 5-fold CV\\(ChatGPT)}
&
0.04
(0.03, 0.06)
&
0.16
(0.15, 0.17)
&
0.60
(0.41, 0.78)
&
0.80
(0.73, 0.86)
\\

&
\makecell{Unseen Data\\(ChatGPT)}
&
0.04
(0.03, 0.05)
&
0.16
(0.15, 0.18)
&
0.64
(0.56, 0.71)
&
0.80
(0.75, 0.83)
\\

&
\makecell{Unseen Data\\(DeepSeek V3)}
&
\textbf{0.05}
\textbf{(0.04, 0.06)}
&
\textbf{0.17}
\textbf{(0.16, 0.19)}
&
\textbf{0.58}
\textbf{(0.51, 0.64)}
&
\textbf{0.73}
\textbf{(0.68, 0.77)}
\\

\midrule

\multirow{6}{*}{\makecell{Bio\\BERT}}
&
\makecell{80/20 5-fold CV\\(ChatGPT)}
&
0.05
(0.04, 0.07)
&
0.19
(0.16, 0.21)
&
0.50
(0.29, 0.71)
&
0.73
(0.66, 0.80)
\\

&
\makecell{Unseen Data\\(ChatGPT)}
&
0.06
(0.05, 0.07)
&
0.19
(0.18, 0.21)
&
0.51
(0.38, 0.61)
&
0.74
(0.69, 0.79)
\\

&
\makecell{Unseen Data\\(DeepSeek V3)}
&
0.06
(0.05, 0.07)
&
0.20
(0.18, 0.22)
&
0.47
(0.36, 0.56)
&
0.66
(0.59, 0.72)
\\

\midrule

\multirow{6}{*}{\makecell{Distil\\BERT}}
&
\makecell{80/20 5-fold CV\\(ChatGPT)}
&
0.04
(0.04, 0.05)
&
0.16
(0.14, 0.17)
&
0.61
(0.52, 0.71)
&
0.78
(0.75, 0.82)
\\

&
\makecell{Unseen Data\\(ChatGPT)}
&
0.04
(0.04, 0.05)
&
0.16
(0.15, 0.18)
&
0.61
(0.50, 0.69)
&
0.80
(0.75, 0.84)
\\

&
\makecell{Unseen Data\\(DeepSeek V3)}
&
0.05
(0.04, 0.06)
&
0.17
(0.16, 0.19)
&
0.58
(0.48, 0.65)
&
\textbf{0.74}
\textbf{(0.69, 0.79)}
\\

\bottomrule
\end{tabular}

\vspace{2mm}

\raggedright
\footnotesize
$^{a}$ MSE: Mean Squared Error.\\
$^{b}$ RMSE: Root Mean Squared Error.\\
$^{c}$ MAE: Mean Absolute Error.\\
$^{d}$ $R^2$: Coefficient of Determination.\\
$^{e}$ ICC: Intraclass Correlation Coefficient.\\
$^{f}$ 95\% CI: Confidence Interval.\\
$^{g}$ CV: Cross-validation.\\
$^{h}$ n: Number of samples.\\
$^{i}$ Values in bold denote the best performing BERT model.
\end{table*}
\begin{table*}[t]
\caption{Performance of all models (1000-word narratives, n = 250).}
\label{app_tab5}
\centering
\begin{tabular}{llcccc}
\toprule
Model & Dataset & MSE & MAE & $R^2$ & ICC \\
& & (95\% CI) & (95\% CI) & (95\% CI) & (95\% CI) \\
\midrule

\multirow{6}{*}{\makecell{BERT\\base}}
&
\makecell{80/20 5-fold CV\\(ChatGPT)}
&
0.06
(0.03, 0.08)
&
0.17
(0.13, 0.21)
&
0.34
(0.31, 0.39)
&
0.65
(0.61, 0.71)
\\

&
\makecell{Unseen Data\\(ChatGPT)}
&
0.05
(0.04, 0.06)
&
0.18
(0.16, 0.22)
&
0.58
(0.48, 0.66)
&
0.78
(0.73, 0.82)
\\

&
\makecell{Unseen Data\\(DeepSeek V3)}
&
\textbf{0.05}
\textbf{(0.04, 0.06)}
&
\textbf{0.18}
\textbf{(0.17, 0.20)}
&
\textbf{0.54}
\textbf{(0.44, 0.63)}
&
\textbf{0.73}
\textbf{(0.67, 0.78)}
\\

\midrule

\multirow{6}{*}{\makecell{Bio\\BERT}}
&
\makecell{80/20 5-fold CV\\(ChatGPT)}
&
0.06
(0.03, 0.08)
&
0.18
(0.15, 0.21)
&
0.37
(0.35, 0.39)
&
0.68
(0.64, 0.70)
\\

&
\makecell{Unseen Data\\(ChatGPT)}
&
0.06
(0.05, 0.07)
&
0.19
(0.18, 0.21)
&
0.50
(0.36, 0.59)
&
0.72
(0.66, 0.76)
\\

&
\makecell{Unseen Data\\(DeepSeek V3)}
&
0.07
(0.06, 0.08)
&
0.22
(0.20, 0.24)
&
0.40
(0.27, 0.49)
&
0.62
(0.56, 0.67)
\\

\midrule

\multirow{6}{*}{\makecell{Distil\\BERT}}
&
\makecell{80/20 5-fold CV\\(ChatGPT)}
&
0.06
(0.03, 0.09)
&
0.19
(0.15, 0.22)
&
0.47
(0.42, 0.51)
&
0.64
(0.61, 0.68)
\\

&
\makecell{Unseen Data\\(ChatGPT)}
&
0.05
(0.04, 0.07)
&
0.18
(0.16, 0.20)
&
0.53
(0.43, 0.61)
&
0.72
(0.66, 0.76)
\\

&
\makecell{Unseen Data\\(DeepSeek V3)}
&
0.06
(0.05, 0.07)
&
0.19
(0.17, 0.21)
&
0.47
(0.37, 0.55)
&
0.65
(0.59, 0.70)
\\

\bottomrule
\end{tabular}

\vspace{2mm}

\raggedright
\footnotesize
$^{a}$ MSE: Mean Squared Error.\\
$^{b}$ RMSE: Root Mean Squared Error.\\
$^{c}$ MAE: Mean Absolute Error.\\
$^{d}$ $R^2$: Coefficient of Determination.\\
$^{e}$ ICC: Intraclass Correlation Coefficient.\\
$^{f}$ 95\% CI: Confidence Interval.\\
$^{g}$ CV: Cross-validation.\\
$^{h}$ n: Number of samples.\\
$^{i}$ Values in bold denote the best performing BERT model.
\end{table*}
\begin{table*}[t]
\caption{Performance of all models (1000-word narratives, n = 100).}
\label{app_tab6}
\centering
\begin{tabular}{llcccc}
\toprule
Model & Dataset & MSE & MAE & $R^2$ & ICC \\
& & (95\% CI) & (95\% CI) & (95\% CI) & (95\% CI) \\
\midrule

\multirow{6}{*}{\makecell{BERT\\base}}
&
\makecell{80/20 5-fold CV\\(ChatGPT)}
&
0.09
(0.03, 0.14)
&
0.23
(0.15, 0.31)
&
0.28
(-0.26, 0.83)
&
0.63
(0.49, 0.77)
\\

&
\makecell{Unseen Data\\(ChatGPT)}
&
0.08
(0.07, 0.09)
&
0.23
(0.21, 0.25)
&
0.29
(0.11, 0.42)
&
0.60
(0.54, 0.66)
\\

&
\makecell{Unseen Data\\(DeepSeek V3)}
&
0.09
(0.08, 0.10)
&
0.24
(0.22, 0.26)
&
0.23
(0.06, 0.35)
&
0.50
(0.42, 0.57)
\\

\midrule

\multirow{6}{*}{\makecell{Bio\\BERT}}
&
\makecell{80/20 5-fold CV\\(ChatGPT)}
&
0.07
(0.02, 0.12)
&
0.22
(0.14, 0.30)
&
0.27
(0.10, 0.78)
&
0.58
(0.45, 0.72)
\\

&
\makecell{Unseen Data\\(ChatGPT)}
&
0.08
(0.06, 0.09)
&
0.23
(0.21, 0.24)
&
0.34
(0.20, 0.44)
&
0.58
(0.52, 0.63)
\\

&
\makecell{Unseen Data\\(DeepSeek V3)}
&
0.10
(0.09, 0.11)
&
0.27
(0.25, 0.29)
&
0.12
(-0.05, 0.24)
&
0.40
(0.33, 0.46)
\\

\midrule

\multirow{6}{*}{\makecell{Distil\\BERT}}
&
\makecell{80/20 5-fold CV\\(ChatGPT)}
&
0.08
(0.03, 0.15)
&
0.22
(0.14, 0.29)
&
0.22
(0.08, 0.40)
&
0.64
(0.51, 0.75)
\\

&
\makecell{Unseen Data\\(ChatGPT)}
&
0.06
(0.05, 0.06)
&
0.19
(0.17, 0.21)
&
0.51
(0.39, 0.60)
&
0.71
(0.65, 0.76)
\\

&
\makecell{Unseen Data\\(DeepSeek V3)}
&
\textbf{0.07}
\textbf{(0.06, 0.09)}
&
\textbf{0.22}
\textbf{(0.20, 0.24)}
&
\textbf{0.35}
\textbf{(0.23, 0.45)}
&
\textbf{0.54}
\textbf{(0.46, 0.60)}
\\

\bottomrule
\end{tabular}

\vspace{2mm}

\raggedright
\footnotesize
$^{a}$ MSE: Mean Squared Error.\\
$^{b}$ RMSE: Root Mean Squared Error.\\
$^{c}$ MAE: Mean Absolute Error.\\
$^{d}$ $R^2$: Coefficient of Determination.\\
$^{e}$ ICC: Intraclass Correlation Coefficient.\\
$^{f}$ 95\% CI: Confidence Interval.\\
$^{g}$ CV: Cross-validation.\\
$^{h}$ n: Number of samples.\\
$^{i}$ Values in bold denote the best performing BERT model.
\end{table*}
\begin{table*}[t]
\caption{Performance of all models (250-word narratives, n = 850).}
\label{app_tab7}
\centering
\begin{tabular}{llcccc}
\toprule
Model & Dataset & MSE & MAE & $R^2$ & ICC \\
& & (95\% CI) & (95\% CI) & (95\% CI) & (95\% CI) \\
\midrule

\multirow{6}{*}{\makecell{BERT\\base}}
&
\makecell{80/20 5-fold CV\\(ChatGPT)}
&
0.04
(0.03,0.04)
&
0.16
(0.14,0.17)
&
0.65
(0.58,0.70)
&
0.82
(0.78,0.85)
\\

&
\makecell{Unseen Data\\(ChatGPT)}
&
0.04
(0.03,0.04)
&
0.15
(0.14,0.16)
&
0.66
(0.58,0.72)
&
0.83
(0.79,0.86)
\\

&
\makecell{Unseen Data\\(DeepSeek V3)}
&
\textbf{0.05}
\textbf{(0.04,0.06)}
&
\textbf{0.15}
\textbf{(0.14,0.17)}
&
\textbf{0.63}
\textbf{(0.55,0.70)}
&
\textbf{0.79}
\textbf{(0.73,0.83)}
\\

\midrule

\multirow{6}{*}{\makecell{Bio\\BERT}}
&
\makecell{80/20 5-fold CV\\(ChatGPT)}
&
0.05
(0.04,0.05)
&
0.15
(0.14,0.17)
&
0.63
(0.56,0.69)
&
0.81
(0.78,0.84)
\\

&
\makecell{Unseen Data\\(ChatGPT)}
&
0.05
(0.04,0.06)
&
0.15
(0.14,0.17)
&
0.60
(0.52,0.68)
&
0.79
(0.73,0.83)
\\

&
\makecell{Unseen Data\\(DeepSeek V3)}
&
0.05
(0.04,0.06)
&
0.17
(0.15,0.19)
&
0.58
(0.49,0.65)
&
0.75
(0.69,0.80)
\\

\midrule

\multirow{6}{*}{\makecell{Distil\\BERT}}
&
\makecell{80/20 5-fold CV\\(ChatGPT)}
&
0.05
(0.04,0.05)
&
0.16
(0.15,0.17)
&
0.62
(0.54,0.69)
&
0.80
(0.77,0.83)
\\

&
\makecell{Unseen Data\\(ChatGPT)}
&
0.04
(0.03,0.05)
&
0.15
(0.14,0.17)
&
0.67
(0.59,0.73)
&
0.83
(0.78,0.86)
\\

&
\makecell{Unseen Data\\(DeepSeek V3)}
&
0.05
(0.04,0.06)
&
0.17
(0.15,0.18)
&
0.61
(0.52,0.68)
&
0.79
(0.74,0.83)
\\

\bottomrule
\end{tabular}

\vspace{2mm}

\raggedright
\footnotesize
$^{a}$ MSE: Mean Squared Error.\\
$^{b}$ RMSE: Root Mean Squared Error.\\
$^{c}$ MAE: Mean Absolute Error.\\
$^{d}$ $R^2$: Coefficient of Determination.\\
$^{e}$ ICC: Intraclass Correlation Coefficient.\\
$^{f}$ 95\% CI: Confidence Interval.\\
$^{g}$ CV: Cross-validation.\\
$^{h}$ n: Number of samples.\\
$^{i}$ Values in bold denote the best performing BERT model.
\end{table*}
\begin{table*}[t]
\caption{Performance of all models (250-word narratives, n = 400).}
\label{app_tab8}
\centering
\begin{tabular}{llcccc}
\toprule
Model & Dataset & MSE & MAE & $R^2$ & ICC \\
& & (95\% CI) & (95\% CI) & (95\% CI) & (95\% CI) \\
\midrule

\multirow{6}{*}{\makecell{BERT\\base}}
&
\makecell{80/20 5-fold CV\\(ChatGPT)}
&
0.04
(0.04,0.06)
&
0.18
(0.16,0.20)
&
0.56
(0.42,0.69)
&
0.77
(0.70,0.83)
\\

&
\makecell{Unseen Data\\(ChatGPT)}
&
0.04
(0.03,0.05)
&
0.15
(0.13,0.17)
&
0.60
(0.42,0.71)
&
0.78
(0.69,0.84)
\\

&
\makecell{Unseen Data\\(DeepSeek V3)}
&
0.07
(0.05,0.09)
&
0.20
(0.18,0.23)
&
0.30
(0.02,0.48)
&
0.65
(0.55,0.73)
\\

\midrule

\multirow{6}{*}{\makecell{Bio\\BERT}}
&
\makecell{80/20 5-fold CV\\(ChatGPT)}
&
0.04
(0.04,0.06)
&
0.17
(0.16,0.20)
&
0.57
(0.43,0.69)
&
0.76
(0.70,0.82)
\\

&
\makecell{Unseen Data\\(ChatGPT)}
&
0.03
(0.02,0.05)
&
0.15
(0.12,0.17)
&
0.66
(0.52,0.75)
&
0.81
(0.74,0.86)
\\

&
\makecell{Unseen Data\\(DeepSeek V3)}
&
0.05
(0.03,0.07)
&
0.16
(0.15,0.19)
&
0.52
(0.34,0.65)
&
0.68
(0.56,0.76)
\\

\midrule

\multirow{6}{*}{\makecell{Distil\\BERT}}
&
\makecell{80/20 5-fold CV\\(ChatGPT)}
&
0.04
(0.03,0.05)
&
0.15
(0.14,0.17)
&
0.66
(0.56,0.75)
&
0.81
(0.76,0.85)
\\

&
\makecell{Unseen Data\\(ChatGPT)}
&
0.04
(0.03,0.05)
&
0.15
(0.13,0.18)
&
0.63
(0.47,0.72)
&
0.78
(0.70,0.83)
\\

&
\makecell{Unseen Data\\(DeepSeek V3)}
&
\textbf{0.05}
\textbf{(0.04,0.07)}
&
\textbf{0.17}
\textbf{(0.15,0.19)}
&
\textbf{0.52}
\textbf{(0.34,0.63)}
&
\textbf{0.69}
\textbf{(0.58,0.75)}
\\

\bottomrule
\end{tabular}

\vspace{2mm}

\raggedright
\footnotesize
$^{a}$ MSE: Mean Squared Error.\\
$^{b}$ RMSE: Root Mean Squared Error.\\
$^{c}$ MAE: Mean Absolute Error.\\
$^{d}$ $R^2$: Coefficient of Determination.\\
$^{e}$ ICC: Intraclass Correlation Coefficient.\\
$^{f}$ 95\% CI: Confidence Interval.\\
$^{g}$ CV: Cross-validation.\\
$^{h}$ n: Number of samples.\\
$^{i}$ Values in bold denote the best performing BERT model.
\end{table*}
\begin{table*}[t]
\caption{Performance of all models (250-word narratives, n = 250).}
\label{app_tab9}
\centering
\begin{tabular}{llcccc}
\toprule
Model & Dataset & MSE & MAE & $R^2$ & ICC \\
& & (95\% CI) & (95\% CI) & (95\% CI) & (95\% CI) \\
\midrule

\multirow{6}{*}{\makecell{BERT\\base}}
&
\makecell{80/20 5-fold CV\\(ChatGPT)}
&
0.05
(0.04,0.06)
&
0.18
(0.15,0.21)
&
0.55
(0.30,0.80)
&
0.76
(0.67,0.85)
\\

&
\makecell{Unseen Data\\(ChatGPT)}
&
0.04
(0.03,0.05)
&
0.16
(0.14,0.18)
&
0.60
(0.38,0.74)
&
0.82
(0.72,0.88)
\\

&
\makecell{Unseen Data\\(DeepSeek V3)}
&
0.06
(0.04,0.09)
&
0.18
(0.15,0.22)
&
0.39
(0.19,0.53)
&
0.64
(0.56,0.72)
\\

\midrule

\multirow{6}{*}{\makecell{Bio\\BERT}}
&
\makecell{80/20 5-fold CV\\(ChatGPT)}
&
0.05
(0.03,0.06)
&
0.17
(0.15,0.19)
&
0.58
(0.35,0.80)
&
0.76
(0.67,0.86)
\\

&
\makecell{Unseen Data\\(ChatGPT)}
&
0.03
(0.02,0.04)
&
0.15
(0.12,0.17)
&
0.70
(0.52,0.82)
&
0.84
(0.75,0.90)
\\

&
\makecell{Unseen Data\\(DeepSeek V3)}
&
\textbf{0.05}
\textbf{(0.04,0.07)}
&
\textbf{0.17}
\textbf{(0.14,0.21)}
&
\textbf{0.52}
\textbf{(0.35,0.63)}
&
\textbf{0.70}
\textbf{(0.59,0.78)}
\\

\midrule

\multirow{6}{*}{\makecell{Distil\\BERT}}
&
\makecell{80/20 5-fold CV\\(ChatGPT)}
&
0.05
(0.04,0.06)
&
0.17
(0.16,0.19)
&
0.60
(0.41,0.78)
&
0.76
(0.66,0.86)
\\

&
\makecell{Unseen Data\\(ChatGPT)}
&
0.04
(0.03,0.05)
&
0.16
(0.13,0.18)
&
0.62
(0.40,0.76)
&
0.81
(0.71,0.88)
\\

&
\makecell{Unseen Data\\(DeepSeek V3)}
&
0.09
(0.06,0.12)
&
0.24
(0.21,0.28)
&
0.40
(0.27,0.48)
&
0.57
(0.48,0.63)
\\

\bottomrule
\end{tabular}

\vspace{2mm}

\raggedright
\footnotesize
$^{a}$ MSE: Mean Squared Error.\\
$^{b}$ RMSE: Root Mean Squared Error.\\
$^{c}$ MAE: Mean Absolute Error.\\
$^{d}$ $R^2$: Coefficient of Determination.\\
$^{e}$ ICC: Intraclass Correlation Coefficient.\\
$^{f}$ 95\% CI: Confidence Interval.\\
$^{g}$ CV: Cross-validation.\\
$^{h}$ n: Number of samples.\\
$^{i}$ Values in bold denote the best performing BERT model.
\end{table*}
\begin{table*}[t]
\caption{Performance of all models (250-word narratives, n = 100).}
\label{app_tab10}
\centering
\begin{tabular}{llcccc}
\toprule
Model & Dataset & MSE & MAE & $R^2$ & ICC \\
& & (95\% CI) & (95\% CI) & (95\% CI) & (95\% CI) \\
\midrule

\multirow{6}{*}{\makecell{BERT\\base}}
&
\makecell{80/20 5-fold CV\\(ChatGPT)}
&
0.05
(0.03,0.08)
&
0.19
(0.14,0.23)
&
0.43
(0.04,0.82)
&
0.66
(0.42,0.90)
\\

&
\makecell{Unseen Data\\(ChatGPT)}
&
0.06
(0.05,0.07)
&
0.19
(0.18,0.21)
&
0.49
(0.36,0.59)
&
0.71
(0.65,0.76)
\\

&
\makecell{Unseen Data\\(DeepSeek V3)}
&
\textbf{0.06}
\textbf{(0.05,0.07)}
&
\textbf{0.20}
\textbf{(0.18,0.21)}
&
\textbf{0.47}
\textbf{(0.36,0.57)}
&
\textbf{0.66}
\textbf{(0.59,0.72)}
\\

\midrule

\multirow{6}{*}{\makecell{Bio\\BERT}}
&
\makecell{80/20 5-fold CV\\(ChatGPT)}
&
0.08
(0.05,0.10)
&
0.22
(0.19,0.26)
&
0.25
(-0.02,0.52)
&
0.41
(0.19,0.63)
\\

&
\makecell{Unseen Data\\(ChatGPT)}
&
0.08
(0.07,0.09)
&
0.24
(0.22,0.26)
&
0.28
(0.13,0.39)
&
0.52
(0.44,0.58)
\\

&
\makecell{Unseen Data\\(DeepSeek V3)}
&
0.08
(0.07,0.09)
&
0.24
(0.22,0.26)
&
0.28
(0.13,0.39)
&
0.52
(0.44,0.58)
\\

\midrule

\multirow{6}{*}{\makecell{Distil\\BERT}}
&
\makecell{80/20 5-fold CV\\(ChatGPT)}
&
0.06
(0.03,0.08)
&
0.19
(0.15,0.24)
&
0.45
(0.23,0.67)
&
0.62
(0.41,0.83)
\\

&
\makecell{Unseen Data\\(ChatGPT)}
&
0.07
(0.06,0.09)
&
0.21
(0.19,0.23)
&
0.35
(0.22,0.46)
&
0.61
(0.54,0.67)
\\

&
\makecell{Unseen Data\\(DeepSeek V3)}
&
0.07
(0.06,0.09)
&
0.20
(0.18,0.22)
&
0.37
(0.22,0.47)
&
0.64
(0.58,0.70)
\\

\bottomrule
\end{tabular}

\vspace{2mm}

\raggedright
\footnotesize
$^{a}$ MSE: Mean Squared Error.\\
$^{b}$ RMSE: Root Mean Squared Error.\\
$^{c}$ MAE: Mean Absolute Error.\\
$^{d}$ $R^2$: Coefficient of Determination.\\
$^{e}$ ICC: Intraclass Correlation Coefficient.\\
$^{f}$ 95\% CI: Confidence Interval.\\
$^{g}$ CV: Cross-validation.\\
$^{h}$ n: Number of samples.\\
$^{i}$ Values in bold denote the best performing BERT model.
\end{table*}
\begin{table*}[t]
\caption{Performance of all models (100-word narratives, n = 400).}
\label{app_tab11}
\centering
\begin{tabular}{llcccc}
\toprule
Model & Dataset & MSE & MAE & $R^2$ & ICC \\
& & (95\% CI) & (95\% CI) & (95\% CI) & (95\% CI) \\
\midrule

\multirow{6}{*}{\makecell{BERT\\base}}
&
\makecell{80/20 5-fold CV\\(ChatGPT)}
&
0.05
(0.04-0.06)
&
0.17
(0.14-0.20)
&
0.59
(0.46-0.72)
&
0.79
(0.75-0.84)
\\

&
\makecell{Unseen Data\\(ChatGPT)}
&
0.04
(0.02-0.05)
&
0.15
(0.13-0.17)
&
0.65
(0.45-0.78)
&
0.83
(0.75-0.89)
\\

&
\makecell{Unseen Data\\(DeepSeek V3)}
&
0.09
(0.06-0.12)
&
0.22
(0.18-0.26)
&
0.15
(-0.14-0.33)
&
0.51
(0.39-0.60)
\\

\midrule

\multirow{6}{*}{\makecell{Bio\\BERT}}
&
\makecell{80/20 5-fold CV\\(ChatGPT)}
&
0.04
(0.03-0.05)
&
0.16
(0.14-0.17)
&
0.66
(0.62-0.70)
&
0.80
(0.78-0.83)
\\

&
\makecell{Unseen Data\\(ChatGPT)}
&
0.04
(0.03-0.05)
&
0.15
(0.13-0.18)
&
0.65
(0.46-0.76)
&
0.81
(0.73-0.86)
\\

&
\makecell{Unseen Data\\(DeepSeek V3)}
&
0.05
(0.03-0.06)
&
0.17
(0.14-0.19)
&
0.53
(0.36-0.64)
&
0.68
(0.56-0.76)
\\

\midrule

\multirow{6}{*}{\makecell{Distil\\BERT}}
&
\makecell{80/20 5-fold CV\\(ChatGPT)}
&
0.04
(0.03-0.05)
&
0.17
(0.15-0.19)
&
0.62
(0.51-0.72)
&
0.78
(0.73-0.84)
\\

&
\makecell{Unseen Data\\(ChatGPT)}
&
0.03
(0.02-0.05)
&
0.14
(0.12-0.17)
&
0.66
(0.43-0.79)
&
0.83
(0.74-0.89)
\\

&
\makecell{Unseen Data\\(DeepSeek V3)}
&
\textbf{0.05}
\textbf{(0.03-0.06)}
&
\textbf{0.16}
\textbf{(0.13-0.18)}
&
\textbf{0.56}
\textbf{(0.40-0.66)}
&
\textbf{0.77}
\textbf{(0.68-0.81)}
\\

\bottomrule
\end{tabular}

\vspace{2mm}

\raggedright
\footnotesize
$^{a}$ MSE: Mean Squared Error.\\
$^{b}$ RMSE: Root Mean Squared Error.\\
$^{c}$ MAE: Mean Absolute Error.\\
$^{d}$ $R^2$: Coefficient of Determination.\\
$^{e}$ ICC: Intraclass Correlation Coefficient.\\
$^{f}$ 95\% CI: Confidence Interval.\\
$^{g}$ CV: Cross-validation.\\
$^{h}$ n: Number of samples.\\
$^{i}$ Values in bold denote the best performing BERT model.
\end{table*}
\begin{table*}[t]
\caption{Performance of all models (100-word narratives, n = 250).}
\label{app_tab12}
\centering
\begin{tabular}{llcccc}
\toprule
Model & Dataset & MSE & MAE & $R^2$ & ICC \\
& & (95\% CI) & (95\% CI) & (95\% CI) & (95\% CI) \\
\midrule

\multirow{6}{*}{\makecell{BERT\\base}}
&
\makecell{80/20 5-fold CV\\(ChatGPT)}
&
0.04
(0.01-0.06)
&
0.14
(0.10-0.19)
&
0.68
(0.54-0.82)
&
0.81
(0.72-0.90)
\\

&
\makecell{Unseen Data\\(ChatGPT)}
&
0.04
(0.02-0.05)
&
0.14
(0.12-0.18)
&
0.64
(0.46-0.74)
&
0.79
(0.69-0.86)
\\

&
\makecell{Unseen Data\\(DeepSeek V3)}
&
0.11
(0.08-0.15)
&
0.27
(0.23-0.32)
&
0.31
(0.00-0.49)
&
0.59
(0.47-0.68)
\\

\midrule

\multirow{6}{*}{\makecell{Bio\\BERT}}
&
\makecell{80/20 5-fold CV\\(ChatGPT)}
&
0.04
(0.02-0.06)
&
0.15
(0.11-0.19)
&
0.65
(0.46-0.85)
&
0.82
(0.73-0.91)
\\

&
\makecell{Unseen Data\\(ChatGPT)}
&
0.03
(0.02-0.04)
&
0.13
(0.10-0.16)
&
0.71
(0.58-0.79)
&
0.82
(0.73-0.87)
\\

&
\makecell{Unseen Data\\(DeepSeek V3)}
&
0.08
(0.06-0.11)
&
0.23
(0.19-0.28)
&
0.48
(0.29-0.60)
&
0.63
(0.52-0.71)
\\

\midrule

\multirow{6}{*}{\makecell{Distil\\BERT}}
&
\makecell{80/20 5-fold CV\\(ChatGPT)}
&
0.04
(0.02-0.05)
&
0.15
(0.11-0.18)
&
0.68
(0.58-0.78)
&
0.83
(0.78-0.87)
\\

&
\makecell{Unseen Data\\(ChatGPT)}
&
0.03
(0.02-0.05)
&
0.14
(0.12-0.17)
&
0.65
(0.50-0.75)
&
0.79
(0.70-0.86)
\\

&
\makecell{Unseen Data\\(DeepSeek V3)}
&
\textbf{0.06}
\textbf{(0.05-0.08)}
&
\textbf{0.20}
\textbf{(0.17-0.24)}
&
\textbf{0.61}
\textbf{(0.41-0.73)}
&
\textbf{0.78}
\textbf{(0.69-0.84)}
\\

\bottomrule
\end{tabular}

\vspace{2mm}

\raggedright
\footnotesize
$^{a}$ MSE: Mean Squared Error.\\
$^{b}$ RMSE: Root Mean Squared Error.\\
$^{c}$ MAE: Mean Absolute Error.\\
$^{d}$ $R^2$: Coefficient of Determination.\\
$^{e}$ ICC: Intraclass Correlation Coefficient.\\
$^{f}$ 95\% CI: Confidence Interval.\\
$^{g}$ CV: Cross-validation.\\
$^{h}$ n: Number of samples.\\
$^{i}$ Values in bold denote the best performing BERT model.
\end{table*}
\begin{table*}[t]
\caption{Performance of all models (100-word narratives, n = 100).}
\label{app_tab13}
\centering
\begin{tabular}{llcccc}
\toprule
Model & Dataset & MSE & MAE & $R^2$ & ICC \\
& & (95\% CI) & (95\% CI) & (95\% CI) & (95\% CI) \\
\midrule

\multirow{6}{*}{\makecell{BERT\\base}}
&
\makecell{80/20 5-fold CV\\(ChatGPT)}
&
0.05
(0.03-0.07)
&
0.18
(0.15-0.21)
&
0.58
(0.43-0.72)
&
0.74
(0.65-0.84)
\\

&
\makecell{Unseen Data\\(ChatGPT)}
&
0.01
(0-0.01)
&
0.06
(0.04-0.09)
&
0.94
(0.85-0.98)
&
0.97
(0.93-0.99)
\\

&
\makecell{Unseen Data\\(DeepSeek V3)}
&
0.29
(0.22-0.37)
&
0.52
(0.45-0.59)
&
-6.98
(-15.91--3.95)
&
0.12
(0.04-0.19)
\\

\midrule

\multirow{6}{*}{\makecell{Bio\\BERT}}
&
\makecell{80/20 5-fold CV\\(ChatGPT)}
&
0.07
(0.06-0.08)
&
0.20
(0.18-0.23)
&
0.41
(0.20-0.62)
&
0.61
(0.44-0.77)
\\

&
\makecell{Unseen Data\\(ChatGPT)}
&
0.01
(0.01-0.02)
&
0.10
(0.07-0.12)
&
0.88
(0.64-0.95)
&
0.94
(0.83-0.97)
\\

&
\makecell{Unseen Data\\(DeepSeek V3)}
&
\textbf{0.24}
\textbf{(0.18-0.31)}
&
\textbf{0.47}
\textbf{(0.40-0.54)}
&
\textbf{-5.62}
\textbf{(-12.93--3.03)}
&
\textbf{0.14}
\textbf{(0.05-0.24)}
\\

\midrule

\multirow{6}{*}{\makecell{Distil\\BERT}}
&
\makecell{80/20 5-fold CV\\(ChatGPT)}
&
0.05
(0.04-0.06)
&
0.17
(0.14-0.19)
&
0.58
(0.47-0.70)
&
0.74
(0.64-0.85)
\\

&
\makecell{Unseen Data\\(ChatGPT)}
&
0.01
(0-0.01)
&
0.06
(0.04-0.08)
&
0.95
(0.84-0.97)
&
0.97
(0.93-0.98)
\\

&
\makecell{Unseen Data\\(DeepSeek V3)}
&
0.27
(0.22-0.33)
&
0.50
(0.44-0.56)
&
-6.42
(-14.01--3.92)
&
0.14
(0.06-0.21)
\\

\bottomrule
\end{tabular}

\vspace{2mm}

\raggedright
\footnotesize
$^{a}$ MSE: Mean Squared Error.\\
$^{b}$ RMSE: Root Mean Squared Error.\\
$^{c}$ MAE: Mean Absolute Error.\\
$^{d}$ $R^2$: Coefficient of Determination.\\
$^{e}$ ICC: Intraclass Correlation Coefficient.\\
$^{f}$ 95\% CI: Confidence Interval.\\
$^{g}$ CV: Cross-validation.\\
$^{h}$ n: Number of samples.\\
$^{i}$ Values in bold denote the best performing BERT model.
\end{table*}
\begin{table*}[t]
\caption{Model performance after data augmentation (100-word narratives, n = 100, $n_{\mathrm{augmented}}$=500).}
\label{app_tab14}
\centering
\begin{tabular}{llcccc}
\toprule
Model & Dataset & MSE & MAE & $R^2$ & ICC \\
& & (95\% CI) & (95\% CI) & (95\% CI) & (95\% CI) \\
\midrule

\multirow{6}{*}{\makecell{BERT\\base}}
&
\makecell{80/20 5-fold CV\\(ChatGPT)}
&
0.01
(0.01-0.01)
&
0.08
(0.06-0.09)
&
0.92
(0.89-0.94)
&
0.96
(0.95-0.97)
\\

&
\makecell{Unseen Data\\(ChatGPT)}
&
0
(0-0.01)
&
0.05
(0.04-0.06)
&
0.97
(0.93-0.98)
&
0.98
(0.97-0.99)
\\

&
\makecell{Unseen Data\\(DeepSeek V3)}
&
\textbf{0.08}
\textbf{(0.05-0.12)}
&
\textbf{0.21}
\textbf{(0.17-0.27)}
&
\textbf{0.27}
\textbf{(-0.06-0.47)}
&
\textbf{0.56}
\textbf{(0.41-0.67)}
\\

\midrule

\multirow{6}{*}{\makecell{Bio\\BERT}}
&
\makecell{80/20 5-fold CV\\(ChatGPT)}
&
0.01
(0.01-0.01)
&
0.07
(0.06-0.08)
&
0.93
(0.91-0.95)
&
0.96
(0.95-0.97)
\\

&
\makecell{Unseen Data\\(ChatGPT)}
&
0
(0-0)
&
0.04
(0.04-0.05)
&
0.97
(0.95-0.99)
&
0.99
(0.98-0.99)
\\

&
\makecell{Unseen Data\\(DeepSeek V3)}
&
0.10
(0.06-0.15)
&
0.24
(0.19-0.30)
&
0.07
(-0.47-0.36)
&
0.47
(0.29-0.61)
\\

\midrule

\multirow{6}{*}{\makecell{Distil\\BERT}}
&
\makecell{80/20 5-fold CV\\(ChatGPT)}
&
0.01
(0.01-0.01)
&
0.07
(0.06-0.08)
&
0.94
(0.91-0.96)
&
0.97
(0.96-0.98)
\\

&
\makecell{Unseen Data\\(ChatGPT)}
&
0
(0-0)
&
0.04
(0.03-0.05)
&
0.98
(0.96-0.99)
&
0.99
(0.98-0.99)
\\

&
\makecell{Unseen Data\\(DeepSeek V3)}
&
0.15
(0.10-0.21)
&
0.30
(0.24-0.37)
&
-0.37
(-1.03--0.01)
&
0.34
(0.19-0.46)
\\

\bottomrule
\end{tabular}

\vspace{2mm}

\raggedright
\footnotesize
$^{a}$ MSE: Mean Squared Error.\\
$^{b}$ RMSE: Root Mean Squared Error.\\
$^{c}$ MAE: Mean Absolute Error.\\
$^{d}$ $R^2$: Coefficient of Determination.\\
$^{e}$ ICC: Intraclass Correlation Coefficient.\\
$^{f}$ 95\% CI: Confidence Interval.\\
$^{g}$ CV: Cross-validation.\\
$^{h}$ n: Number of samples.\\
$^{i}$ Values in bold denote the best performing BERT model.
\end{table*}
\begin{table*}[t]
\caption{Comparison of model performance with (Appendix Table 14)/without (Appendix Table 13) data augmentation for 100-word narratives, n =100, $n_{\mathrm{augmented}}$=500.}
\label{app_tab15}
\centering
\begin{tabular}{llcccc}
\toprule
Model & Dataset & MSE & MAE & $R^2$ & ICC \\
& & (95\% CI) & (95\% CI) & (95\% CI) & (95\% CI) \\
\midrule

\multirow{6}{*}{\makecell{BERT\\base}}
&
\makecell{80/20 5-fold CV\\(ChatGPT)}
&
0.05 $\rightarrow$ 0.01
$(\downarrow)$
&
0.18 $\rightarrow$ 0.08 $(\downarrow)$
&
0.58 $\rightarrow$ 0.92 $(\uparrow)$
&
0.74 $\rightarrow$ 0.96 $(\uparrow)$
\\

&
\makecell{Unseen Data\\(ChatGPT)}
&
0.01 $\rightarrow$ 0.00
$(\downarrow)$
&
0.06 $\rightarrow$ 0.05 $(\downarrow)$
&
0.94 $\rightarrow$ 0.97 $(\uparrow)$
&
0.97 $\rightarrow$ 0.98 $(\uparrow)$
\\

&
\makecell{Unseen Data\\(DeepSeek V3)}
&
\textbf{0.29 $\rightarrow$ 0.08}
$(\downarrow)$
&
\textbf{0.52 $\rightarrow$ 0.21}$(\downarrow)$
&
\textbf{-6.98 $\rightarrow$ 0.27}$(\uparrow)$
&
\textbf{0.12 $\rightarrow$ 0.56}$(\uparrow)$
\\

\midrule

\multirow{6}{*}{\makecell{Bio\\BERT}}
&
\makecell{80/20 5-fold CV\\(ChatGPT)}
&
0.07 $\rightarrow$ 0.01
$(\downarrow)$
&
0.20 $\rightarrow$ 0.07 $(\downarrow)$
&
0.41 $\rightarrow$ 0.93 $(\uparrow)$
&
0.61 $\rightarrow$ 0.96 $(\uparrow)$
\\

&
\makecell{Unseen Data\\(ChatGPT)}
&
0.01 $\rightarrow$ 0.00
$(\downarrow)$
&
0.10 $\rightarrow$ 0.04 $(\downarrow)$
&
0.88 $\rightarrow$ 0.97 $(\uparrow)$
&
0.94 $\rightarrow$ 0.99 $(\uparrow)$
\\

&
\makecell{Unseen Data\\(DeepSeek V3)}
&
\textbf{0.24 $\rightarrow$ 0.10}
$(\downarrow)$
&
\textbf{0.47 $\rightarrow$ 0.24}$(\downarrow)$
&
\textbf{-5.62 $\rightarrow$ 0.07}$(\uparrow)$
&
\textbf{0.14 $\rightarrow$ 0.47}$(\uparrow)$
\\

\midrule

\multirow{6}{*}{\makecell{Distil\\BERT}}
&
\makecell{80/20 5-fold CV\\(ChatGPT)}
&
0.05 $\rightarrow$ 0.01
$(\downarrow)$
&
0.17 $\rightarrow$ 0.07 $(\downarrow)$
&
0.58 $\rightarrow$ 0.94 $(\uparrow)$
&
0.74 $\rightarrow$ 0.97 $(\uparrow)$
\\

&
\makecell{Unseen Data\\(ChatGPT)}
&
0.01 $\rightarrow$ 0.00
$(\downarrow)$
&
0.06 $\rightarrow$ 0.04 $(\downarrow)$
&
0.95 $\rightarrow$ 0.98 $(\uparrow)$
&
0.97 $\rightarrow$ 0.99 $(\uparrow)$
\\

&
\makecell{Unseen Data\\(DeepSeek V3)}
&
\textbf{0.27 $\rightarrow$ 0.15}
$(\downarrow)$
&
\textbf{0.50 $\rightarrow$ 0.30}$(\downarrow)$
&
\textbf{-6.42 $\rightarrow$ 0.37}$(\uparrow)$
&
\textbf{0.14 $\rightarrow$ 0.34}$(\uparrow)$
\\

\bottomrule
\end{tabular}

\vspace{2mm}

\raggedright
\footnotesize
$^{a}$ MSE: Mean Squared Error.\\
$^{b}$ RMSE: Root Mean Squared Error.\\
$^{c}$ MAE: Mean Absolute Error.\\
$^{d}$ $R^2$: Coefficient of Determination.\\
$^{e}$ ICC: Intraclass Correlation Coefficient.\\
$^{f}$ 95\% CI: Confidence Interval.\\
$^{g}$ CV: Cross-validation.\\
$^{h}$ n: Number of samples.
\end{table*}
\begin{table*}[t]
\caption{Model performance after data augmentation (100-word narratives, n = 850, $n_{\mathrm{augmented}}$=4250).}
\label{app_tab16}
\centering
\begin{tabular}{llcccc}
\toprule
Model & Dataset & MSE & MAE & $R^2$ & ICC \\
& & (95\% CI) & (95\% CI) & (95\% CI) & (95\% CI) \\
\midrule

\multirow{6}{*}{\makecell{BERT\\base}}
&
\makecell{80/20 5-fold CV\\(ChatGPT)}
&
0.01
(0.01,0.01)
&
0.06
(0.05,0.07)
&
0.95
(0.94,0.96)
&
0.98
(0.97,0.98)
\\

&
\makecell{Unseen Data\\(ChatGPT)}
&
0.03
(0.02,0.04)
&
0.13
(0.11,0.15)
&
0.79
(0.69,0.86)
&
0.88
(0.83,0.92)
\\

&
\makecell{Unseen Data\\(DeepSeek V3)}
&
\textbf{0.03 (0.02,0.03)}
&
\textbf{0.12 (0.11,0.14)}
&
\textbf{0.77 (0.71,0.82)}
&
\textbf{0.87 (0.83,0.90)}
\\

\midrule

\multirow{6}{*}{\makecell{Bio\\BERT}}
&
\makecell{80/20 5-fold CV\\(ChatGPT)}
&
0.01
(0.01,0.02)
&
0.05
(0.04,0.07)
&
0.92
(0.90,0.94)
&
0.97
(0.96,0.98)
\\

&
\makecell{Unseen Data\\(ChatGPT)}
&
0.03
(0.02,0.03)
&
0.13
(0.11,0.15)
&
0.80
(0.71,0.86)
&
0.88
(0.83,0.92)
\\

&
\makecell{Unseen Data\\(DeepSeek V3)}
&
0.03
(0.03,0.04)
&
0.14
(0.12,0.15)
&
0.71
(0.64,0.78)
&
0.84
(0.80,0.87)
\\

\midrule

\multirow{6}{*}{\makecell{Distil\\BERT}}
&
\makecell{80/20 5-fold CV\\(ChatGPT)}
&
0.01
(0.01,0.01)
&
0.06
(0.05,0.07)
&
0.95
(0.94,0.96)
&
0.98
(0.97,0.98)
\\

&
\makecell{Unseen Data\\(ChatGPT)}
&
0.02
(0.02,0.03)
&
0.12
(0.10,0.14)
&
0.82
(0.74,0.87)
&
0.89
(0.84,0.92)
\\

&
\makecell{Unseen Data\\(DeepSeek V3)}
&
0.04
(0.03,0.05)
&
0.14
(0.13,0.16)
&
0.68
(0.60,0.75)
&
0.82
(0.78,0.86)
\\

\bottomrule
\end{tabular}

\vspace{2mm}

\raggedright
\footnotesize
$^{a}$ MSE: Mean Squared Error.\\
$^{b}$ RMSE: Root Mean Squared Error.\\
$^{c}$ MAE: Mean Absolute Error.\\
$^{d}$ $R^2$: Coefficient of Determination.\\
$^{e}$ ICC: Intraclass Correlation Coefficient.\\
$^{f}$ 95\% CI: Confidence Interval.\\
$^{g}$ CV: Cross-validation.\\
$^{h}$ n: Number of samples.\\
$^{i}$ Values in bold denote the best performing BERT model.
\end{table*}
\begin{table*}[t]
\caption{Comparison of model performance without (Table 3)/with (Appendix Table 16) data augmentation for 100-word narratives, n =850, $n_{\mathrm{augmented}}$=4250.}
\label{app_tab17}
\centering
\begin{tabular}{llcccc}
\toprule
Model & Dataset & MSE & MAE & $R^2$ & ICC \\
& & (95\% CI) & (95\% CI) & (95\% CI) & (95\% CI) \\
\midrule

\multirow{6}{*}{\makecell{BERT\\base}}
&
\makecell{80/20 5-fold CV\\(ChatGPT)}
&
0.03 $\rightarrow$ 0.01
$(\downarrow)$
&
0.13 $\rightarrow$ 0.06
$(\downarrow)$
&
0.76 $\rightarrow$ 0.95
$(\uparrow)$
&
0.87 $\rightarrow$ 0.98
$(\uparrow)$
\\

&
\makecell{Unseen Data\\(ChatGPT)}
&
0.03 $\rightarrow$ 0.03
$(-)$
&
0.13 $\rightarrow$ 0.13
$(-)$
&
0.75 $\rightarrow$ 0.79
$(\uparrow)$
&
0.89 $\rightarrow$ 0.88
$(\approx)$
\\

&
\makecell{Unseen Data\\(DeepSeek V3)}
&
0.03 $\rightarrow$ 0.03
$(-)$
&
0.13 $\rightarrow$ 0.12
$(\downarrow)$
&
0.77 $\rightarrow$ 0.77
$(-)$
&
0.85 $\rightarrow$ 0.87
$(\uparrow)$
\\

\midrule

\multirow{6}{*}{\makecell{Bio\\BERT}}
&
\makecell{80/20 5-fold CV\\(ChatGPT)}
&
0.03 $\rightarrow$ 0.01
$(\downarrow)$
&
0.12 $\rightarrow$ 0.05
$(\downarrow)$
&
0.78 $\rightarrow$ 0.92
$(\uparrow)$
&
0.88 $\rightarrow$ 0.97
$(\uparrow)$
\\

&
\makecell{Unseen Data\\(ChatGPT)}
&
0.02 $\rightarrow$ 0.03
$(\uparrow)$
&
0.12 $\rightarrow$ 0.13
$(\uparrow)$
&
0.80 $\rightarrow$ 0.80
$(-)$
&
0.90 $\rightarrow$ 0.88
$(\approx)$
\\

&
\makecell{Unseen Data\\(DeepSeek V3)}
&
0.03 $\rightarrow$ 0.03
$(-)$
&
0.14 $\rightarrow$ 0.14
$(-)$
&
0.72 $\rightarrow$ 0.71
$(\approx)$
&
0.84 $\rightarrow$ 0.84
$(-)$
\\

\midrule

\multirow{6}{*}{\makecell{Distil\\BERT}}
&
\makecell{80/20 5-fold CV\\(ChatGPT)}
&
0.03 $\rightarrow$ 0.01
$(\downarrow)$
&
0.13 $\rightarrow$ 0.06
$(\downarrow)$
&
0.76 $\rightarrow$ 0.95
$(\uparrow)$
&
0.88 $\rightarrow$ 0.98
$(\uparrow)$
\\

&
\makecell{Unseen Data\\(ChatGPT)}
&
0.02 $\rightarrow$ 0.02
$(-)$
&
0.12 $\rightarrow$ 0.12
$(-)$
&
0.81 $\rightarrow$ 0.82
$(\uparrow)$
&
0.90 $\rightarrow$ 0.89
$(\approx)$
\\

&
\makecell{Unseen Data\\(DeepSeek V3)}
&
0.04 $\rightarrow$ 0.04
$(-)$
&
0.14 $\rightarrow$ 0.14
$(-)$
&
0.68 $\rightarrow$ 0.68
$(-)$
&
0.82 $\rightarrow$ 0.82
$(-)$
\\

\bottomrule
\end{tabular}

\vspace{2mm}

\raggedright
\footnotesize
$^{a}$ MSE: Mean Squared Error.\\
$^{b}$ RMSE: Root Mean Squared Error.\\
$^{c}$ MAE: Mean Absolute Error.\\
$^{d}$ $R^2$: Coefficient of Determination.\\
$^{e}$ ICC: Intraclass Correlation Coefficient.\\
$^{f}$ 95\% CI: Confidence Interval.\\
$^{g}$ CV: Cross-validation.\\
$^{h}$ n: Number of samples.
\end{table*}
\begin{table*}[t]
\caption{Model performance after data augmentation (100-word narratives, n = 250, $n_{\mathrm{augmented}}$=1250).}
\label{app_tab18}
\centering
\begin{tabular}{llcccc}
\toprule
Model & Dataset & MSE & MAE & $R^2$ & ICC \\
& & (95\% CI) & (95\% CI) & (95\% CI) & (95\% CI) \\
\midrule

\multirow{6}{*}{\makecell{BERT\\base}}
&
\makecell{80/20 5-fold CV\\(ChatGPT)}
&
0.01
(0.01,0.01)
&
0.07
(0.05,0.10)
&
0.86
(0.80,0.91)
&
0.90
(0.86,0.94)
\\

&
\makecell{Unseen Data\\(ChatGPT)}
&
0.03
(0.03,0.04)
&
0.14
(0.13,0.15)
&
0.72
(0.65,0.77)
&
0.83
(0.80,0.87)
\\

&
\makecell{Unseen Data\\(DeepSeek V3)}
&
0.04
(0.04,0.05)
&
0.16
(0.14,0.18)
&
0.62
(0.54,0.69)
&
0.76
(0.71,0.80)
\\

\midrule

\multirow{6}{*}{\makecell{Bio\\BERT}}
&
\makecell{80/20 5-fold CV\\(ChatGPT)}
&
0.02
(0.01,0.03)
&
0.09
(0.05,0.07)
&
0.82
(0.73,0.89)
&
0.90
(0.85,0.95)
\\

&
\makecell{Unseen Data\\(ChatGPT)}
&
0.03
(0.03,0.04)
&
0.14
(0.12,0.15)
&
0.71
(0.66,0.76)
&
0.81
(0.77,0.84)
\\

&
\makecell{Unseen Data\\(DeepSeek V3)}
&
0.04
(0.04,0.05)
&
0.16
(0.14,0.17)
&
0.61
(0.54,0.68)
&
0.73
(0.68,0.78)
\\

\midrule

\multirow{6}{*}{\makecell{Distil\\BERT}}
&
\makecell{80/20 5-fold CV\\(ChatGPT)}
&
0.03
(0.01,0.04)
&
0.07
(0.05,0.10)
&
0.85
(0.79,0.90)
&
0.88
(0.81,0.91)
\\

&
\makecell{Unseen Data\\(ChatGPT)}
&
0.03
(0.02,0.04)
&
0.13
(0.12,0.15)
&
0.75
(0.68,0.80)
&
0.85
(0.81,0.88)
\\

&
\makecell{Unseen Data\\(DeepSeek V3)}
&
\textbf{0.04 (0.03,0.05)}
&
\textbf{0.15 (0.14,0.17)}
&
\textbf{0.65 (0.57,0.72)}
&
\textbf{0.78 (0.73,0.82)}
\\

\bottomrule
\end{tabular}

\vspace{2mm}

\raggedright
\footnotesize
$^{a}$ MSE: Mean Squared Error.\\
$^{b}$ RMSE: Root Mean Squared Error.\\
$^{c}$ MAE: Mean Absolute Error.\\
$^{d}$ $R^2$: Coefficient of Determination.\\
$^{e}$ ICC: Intraclass Correlation Coefficient.\\
$^{f}$ 95\% CI: Confidence Interval.\\
$^{g}$ CV: Cross-validation.\\
$^{h}$ n: Number of samples.\\
$^{i}$ Values in bold denote the best performing BERT model.
\end{table*}
\begin{table*}[t]
\caption{Comparison of model performance without (Appendix Table 12)/with (Appendix Table 18) data augmentation for 100-word narratives, n =250, $n_{\mathrm{augmented}}$=1250.}
\label{app_tab19}
\centering
\begin{tabular}{llcccc}
\toprule
Model & Dataset & MSE & MAE & $R^2$ & ICC \\
& & (95\% CI) & (95\% CI) & (95\% CI) & (95\% CI) \\
\midrule

\multirow{6}{*}{\makecell{BERT\\base}}
&
\makecell{80/20 5-fold CV\\(ChatGPT)}
&
0.04 $\rightarrow$ 0.01
$(\downarrow)$
&
0.14 $\rightarrow$ 0.07
$(\downarrow)$
&
0.68 $\rightarrow$ 0.86
$(\uparrow)$
&
0.81 $\rightarrow$ 0.90
$(\uparrow)$
\\

&
\makecell{Unseen Data\\(ChatGPT)}
&
0.04 $\rightarrow$ 0.03
$(\downarrow)$
&
0.14 $\rightarrow$ 0.14
$(\approx)$
&
0.64 $\rightarrow$ 0.72
$(\uparrow)$
&
0.79 $\rightarrow$ 0.83
$(\uparrow)$
\\

&
\makecell{Unseen Data\\(DeepSeek V3)}
&
0.11 $\rightarrow$ 0.04
$(\downarrow)$
&
0.27 $\rightarrow$ 0.16
$(\downarrow)$
&
0.31 $\rightarrow$ 0.62
$(\uparrow)$
&
0.59 $\rightarrow$ 0.76
$(\uparrow)$
\\

\midrule

\multirow{6}{*}{\makecell{Bio\\BERT}}
&
\makecell{80/20 5-fold CV\\(ChatGPT)}
&
0.04 $\rightarrow$ 0.02
$(\downarrow)$
&
0.15 $\rightarrow$ 0.09
$(\downarrow)$
&
0.65 $\rightarrow$ 0.82
$(\uparrow)$
&
0.82 $\rightarrow$ 0.90
$(\uparrow)$
\\

&
\makecell{Unseen Data\\(ChatGPT)}
&
0.03 $\rightarrow$ 0.03
$(\approx)$
&
0.13 $\rightarrow$ 0.14
$(\approx)$
&
0.71 $\rightarrow$ 0.71
$(\approx)$
&
0.82 $\rightarrow$ 0.81
$(\approx)$
\\

&
\makecell{Unseen Data\\(DeepSeek V3)}
&
0.08 $\rightarrow$ 0.04
$(\downarrow)$
&
0.23 $\rightarrow$ 0.16
$(\downarrow)$
&
0.48 $\rightarrow$ 0.61
$(\uparrow)$
&
0.63 $\rightarrow$ 0.73
$(\uparrow)$
\\

\midrule

\multirow{6}{*}{\makecell{Distil\\BERT}}
&
\makecell{80/20 5-fold CV\\(ChatGPT)}
&
0.04 $\rightarrow$ 0.03
$(\downarrow)$
&
0.15 $\rightarrow$ 0.07
$(\downarrow)$
&
0.68 $\rightarrow$ 0.85
$(\uparrow)$
&
0.83 $\rightarrow$ 0.88
$(\uparrow)$
\\

&
\makecell{Unseen Data\\(ChatGPT)}
&
0.03 $\rightarrow$ 0.03
$(\approx)$
&
0.14 $\rightarrow$ 0.13
$(\downarrow)$
&
0.65 $\rightarrow$ 0.75
$(\uparrow)$
&
0.79 $\rightarrow$ 0.85
$(\uparrow)$
\\

&
\makecell{Unseen Data\\(DeepSeek V3)}
&
0.06 $\rightarrow$ 0.04
$(\downarrow)$
&
0.20 $\rightarrow$ 0.15
$(\downarrow)$
&
0.61 $\rightarrow$ 0.65
$(\uparrow)$
&
0.78 $\rightarrow$ 0.78
$(\approx)$
\\

\bottomrule
\end{tabular}

\vspace{2mm}

\raggedright
\footnotesize
$^{a}$ MSE: Mean Squared Error.\\
$^{b}$ RMSE: Root Mean Squared Error.\\
$^{c}$ MAE: Mean Absolute Error.\\
$^{d}$ $R^2$: Coefficient of Determination.\\
$^{e}$ ICC: Intraclass Correlation Coefficient.\\
$^{f}$ 95\% CI: Confidence Interval.\\
$^{g}$ CV: Cross-validation.\\
$^{h}$ n: Number of samples.
\end{table*}

\begin{figure}[htbp]
    \centering
    \includegraphics[width=0.95\linewidth]{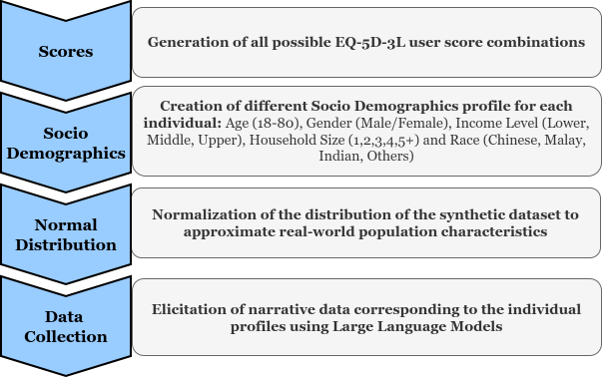}
    \caption{Overview of the synthetic data generation process
    PROMs: patient-reported outcome measures. EQ-5D-3L: EuroQol 5-Dimension 3-Level questionnaire
}
    \label{fig3}
\end{figure}

\subsection{Appendix Box}

\begin{appendixbox}[title={Sample prompt used for synthetic data generation with ChatGPT and DeepSeek.}]
Consider an individual reporting in a survey that they have no problems in walking about, no problems with self-care, no problems with performing their usual activities, no pains or discomforts, not anxious or depressed and belongs to the following socio-demographic factors: Age: 41, Gender: Male, Race: Chinese, Income Level: Upper-Middle, Household Size: 2. Write a narrative of about 250 words from the perspective of this individual, describing their health and lifestyle in their own words. Ensure the narrative conveys the essence of their reported health conditions and personal experiences. Avoid using direct quotes from the survey and avoid using the words: self-care, anxious, anxiety, anxieties, depression, depressions, depressed, discomfort, discomforts, perform, performs, performing and strings such as walking about, usual activities, unable to wash and unable to dress.
\end{appendixbox}

\subsection{Appendix Supplement1:(Singapore coefficients)}
Scoring rule:
\[
\begin{aligned}
U = 1 - (&0.1678M2 + 0.3040M3 + 0.1615S2 + 0.3465S3 \\
          &+0.2555U2 + 0.3209U3 + 0.1462P2 + 0.2291P3 \\
          &+0.1501A2 + 0.2784A3 + 0.2905N3).
\end{aligned}
\]

\subsection{Appendix Supplement 2: Data Augmentation}
Data augmentation is crucial for natural language processing regression tasks since these models need to establish fine-grained mappings between linguistic input and continuous numerical targets and so these models generally require more data diversity than those for classification tasks. Augmentation enhances the size and diversity of training data, making models more generalizable to alternative phrasings, vocabulary, and syntax that might align with similar or subtly different values of the target [18,19]. It also reduces the risk of overfitting by training models on semantically consistent but diversified textual inputs, a feature particularly useful when annotated regression datasets are small, imbalanced or expensive to acquire [18,19]. 

Among standard NLP augmentation techniques, contextual word replacement with masked language models (BERT) is advantageous for regression tasks as it produces lexical variations which are context-aware and retains semantic information of the original sentence -an essential requirement when target labels represent continuous values rather than discrete values [8,19]. Back-translation generates high quality paraphrases that change the surface form but preserve the semantics of the original sentence, helping the model generalizing on various expressions of the same sentiment intensity [22]. Although synonym replacement using lexical resources such as WordNet remains useful within a limited moderation [21], it can introduce subtle shifts in sentiment that may reduce regression performance [19]. In contrast, keyboard-based noise injection offers strong semantic reliability and improves robustness to naturally occurring input noise, but it contributes minimally to learning the fine-grained semantic distinctions required for accurate score prediction [19]. However, random deletions, swaps, insert based augmentations leads to very frequent meaning changes and therefore large amounts of label noise are not appropriate for continuous sentiment regression as even small mistakes in input text would cause the model to make bad predictions [18, 19].

\end{document}